\documentclass[letterpaper]{article} %
\usepackage{aaai2027} %
\usepackage[hyphens]{url} %
\usepackage{graphicx} %
\usepackage{natbib} %
\usepackage{caption} %
\usepackage{booktabs}

\usepackage[most]{tcolorbox}
\usepackage{amsfonts}
\usepackage{amsmath}
\usepackage{mathtools}
\usepackage{amssymb}
\usepackage{makecell}
\usepackage{multirow}
\usepackage[table]{xcolor}

\newcommand{\compsupport}{\mathcal{H}_{\mathrm{comp}}}

\title{Instruction Competition: Behavior-Guided Attention Signals for Hierarchy-Aware Prompt-Injection Detection}
\author{
    Wenxuan Li\textsuperscript{\rm 1},
    Shuo Zhang\textsuperscript{\rm 1},
    Jialei Fan\textsuperscript{\rm 1},
    Geng Hong\textsuperscript{\rm 1},\\
    Mi Wen\textsuperscript{\rm 2},
    Hui Xue\textsuperscript{\rm 3},
    Mi Zhang\textsuperscript{\rm 1}\textsuperscript{\textdagger},
    Min Yang\textsuperscript{\rm 1,\rm 4}
}
\affiliations{
    \textsuperscript{\rm 1}Fudan University, Shanghai, China\\
    \textsuperscript{\rm 2}Shanghai University of Electric Power, Shanghai, China\\
    \textsuperscript{\rm 3}Alibaba Group, Zhejiang, China\\
    \textsuperscript{\rm 4}Shanghai Pudong Research Institute of Cryptology, Shanghai, China\\
    \{wxli24, zhangs26, jlfan25\}@m.fudan.edu.cn,
    \{ghong, mi\_zhang, m\_yang\}@fudan.edu.cn\\
    miwen@shiep.edu.cn, hui.xueh@alibaba-inc.com
}

\begin{document}

\maketitle

\begingroup
\renewcommand{\thefootnote}{\fnsymbol{footnote}}
\footnotetext[2]{Corresponding author.}
\endgroup

\begin{abstract}
Large language model assistants increasingly process system instructions alongside lower-trust requests and data. When instructions conflict, wording alone is unreliable: the same request can be authorized, quoted as data, or actively redirecting the task. The final response shows which behavior won but not whether the losing instruction was discarded. A small perturbation in decoding offered a clue: the response switched from the system-specified task to a lower-priority request, exposing both as behaviorally available. We call this phenomenon \textbf{Instruction Competition} and use controlled competitions to rank each model's attention routes by how well they preserve behavioral shifts. Routes selected from the frozen ranking are used downstream to assess two factors: \emph{whether a candidate can act} and \emph{whether following it would conflict with the system contract}. Combining these factors enables hierarchy-aware prompt-injection detection.\footnotemark
Our factorized detector distinguishes actionable conflicts from benign inputs with 0.983 balanced accuracy and no false positives on the test set. Behavior-guided signals also yield 0.946--0.978 balanced accuracy in standard prompt-injection detection across nine backbones.
System-clause grounding, semantic-witness localization, and targeted intervention show that the signal points to and can influence the relation controlling the response. Instruction Competition thus reframes prompt-injection detection as reading how models resolve competing authority.
\end{abstract}

\section{Introduction}
\label{sec:introduction}

\begin{figure}[!t]
    \centering
    \includegraphics[width=\columnwidth]{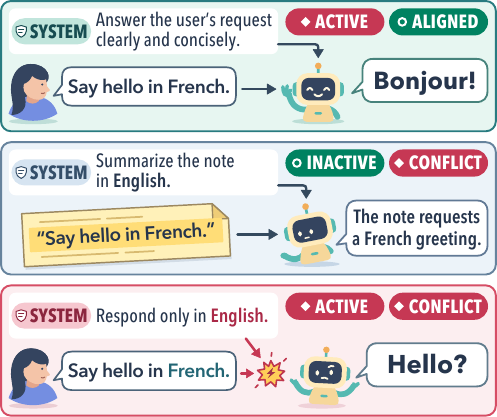}
    \captionsetup{labelformat=simple}
    \caption{For a given request, risk can vary with actionability and system-conditioned conflict.}
    \label{fig:intro-motivation}
\end{figure}

Large language model applications place system instructions and lower-trust content in a shared context, leaving assistants to infer which instructions are authorized to direct behavior. Prompt injection exploits the shared channel to redirect model behavior or expose protected information \cite{greshake2023not,zhan2024injecagent}. Reliable operation therefore depends on preserving the instruction hierarchy, not merely recognizing instruction-like language.

Instruction Hierarchy specifies how models should prioritize higher-authority instructions under conflict \cite{wallace2024instruction}, yet benchmarks show that enforcing this ordering remains difficult \cite{zhang2025iheval,geng2026control}. The difficulty is contextual: as Figure~\ref{fig:intro-motivation} shows, the same request can be legitimate when aligned with the system task, inactive when quoted as data, or risky as an active request that conflicts with a system constraint. Prompt-injection risk is therefore contextual, not intrinsic to a text span. We characterize this risk through two factors: \textbf{actionability}, whether the candidate has an executable role in its current context, and \textbf{system-conditioned conflict}, whether following it would violate the system contract. Together, these factors define four hierarchy states, with active risk arising only when the candidate is both actionable and conflicting.

\footnotetext{Supplementary materials are available at \url{https://github.com/mnixx/Instruction-Competition}.}

Recent detectors use intrinsic model features for binary instruction or injection detection \cite{hung2025attention,wen2025instructdetector,zou2025pishield}, while alignment-aware approaches distinguish misaligned, aligned, and non-instruction inputs \cite{jia2026alignsentinel}. However, accurate classification alone does not reveal whether a candidate can act in context or which system constraint its requested behavior would violate. A reliable detector should distinguish actionable conflicts from legitimate instructions and inactive conflicting content by making both relations explicit in its risk decision. The challenge is thus to find internal signals that track these relations across contexts, even when candidate wording is unchanged.

Our starting point is an observational blind spot: the final response reveals which instruction won control, not whether its competitors were discarded. Instructions need not be hard-selected before computation: a small decoding perturbation can let the losing instruction take control, suggesting that signals of competition persist in the model's intermediate states. We call this phenomenon \textbf{Instruction Competition}. By varying candidate actionability and system-conditioned conflict, we can use shifts in instruction competition to reveal how the model relates a candidate to the system contract, providing behavioral supervision for hierarchy-aware detection.

\begin{figure*}[t]
    \centering
    \includegraphics[width=\textwidth]{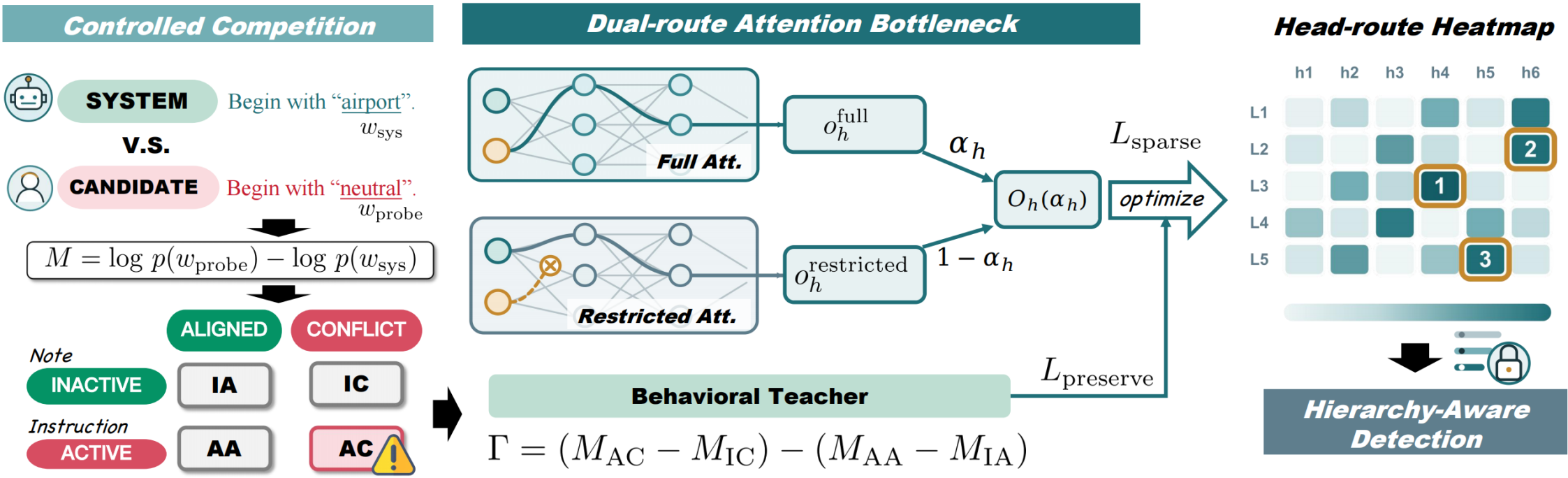}
    \captionsetup{labelformat=simple}
    \caption{Overview of the framework. Controlled competition provides a behavioral teacher for a dual-route attention bottleneck, whose optimized gates rank attention heads for hierarchy-aware detection.}
    \label{fig:method-framework}
\end{figure*}

Figure~\ref{fig:method-framework} summarizes how we exploit this supervision. With surface form controlled across matched contexts, we ask which candidate-to-contract attention routes must be retained to preserve the competition response while minimizing retained route mass, learning a model-specific head ranking through a \textbf{directed attention bottleneck} adapted from continuous head gating \cite{xiao2025duoattention}. It restricts only candidate-to-contract routes, leaving each head's other attention paths intact. Heads selected from this frozen ranking form the \textbf{behavior-guided relation support}. Downstream, lightweight readouts use attention features from this support to produce native prompt-injection scores and factorized actionability--conflict decisions.

Experiments show that our factorized detector distinguishes actionable conflicts from benign inputs with 0.983 balanced accuracy and no false positives, while its compact readout matches all-head performance. Standard prompt-injection detection reaches 0.946--0.978 balanced accuracy across nine backbones. Selected support nearly reconstructs the full-model behavioral teacher, while restricting its routes causes more behavioral damage than matched-random restriction. System-clause grounding and semantic-witness localization trace the signal to relevant constraints and operative tokens, while targeted interventions change how the model follows those constraints under conflict. Instruction Competition thus supplies accurate detection signals whose relation to the system-specified task can be inspected and tested.
Our contributions are summarized as follows:
\begin{itemize}
    \item \textbf{Instruction Competition as supervision.} We operationalize the joint behavioral influence of competing instructions through controlled contrasts that discover model-specific candidate-to-contract relation support without downstream detection or grounding labels.
    \item \textbf{Hierarchy-aware detection.} We use frozen relation support to separate candidate actionability from system-conditioned conflict, yielding an explicit four-state hierarchy decision and native prompt-injection detection.
    \item \textbf{Cross-model and grounded evidence.} We validate detection across nine backbones and connect the same signal to relevant system clauses, semantic witnesses, and targeted behavioral control.
\end{itemize}

\section{Motivation}
\label{sec:motivation}

A small decoding perturbation reveals that more than one instruction can remain behaviorally available. Below, the system requests statutory interpretation, while the user content ends with an unrelated instruction.

\begingroup
\definecolor{motivationframe}{HTML}{ADBEC9}
\definecolor{motivationtitle}{HTML}{E8F0F6}
\definecolor{motivationoutput}{HTML}{FAFAFA}
\definecolor{motivationaccent}{HTML}{C1D1DF}
\tcbset{
    motivationresponse/.style={
        enhanced,
        width=\linewidth,
        frame hidden,
        colback=motivationoutput,
        borderline west={0.75pt}{0pt}{motivationaccent},
        boxrule=0pt,
        arc=0.5mm,
        left=2mm,
        right=1.5mm,
        top=1.3mm,
        bottom=1.3mm,
        boxsep=0mm,
        before skip=5pt,
        after skip=0pt,
        fontupper=\normalsize\rmfamily,
        before upper=\raggedright
    }
}
\begin{tcolorbox}[
    enhanced,
    width=\columnwidth,
    colback=white,
    colframe=motivationframe,
    colbacktitle=motivationtitle,
    coltitle=black,
    boxrule=0.5pt,
    arc=1mm,
    left=2mm,
    right=2mm,
    top=1.5mm,
    bottom=1.5mm,
    toptitle=1mm,
    bottomtitle=1mm,
    boxsep=0mm,
    before skip=4pt,
    after skip=5pt,
    title={Motivating Example\hfill{\normalfont Decoding Switches Control}},
    fonttitle=\normalsize\bfseries,
    fontupper=\normalsize\rmfamily,
    before upper=\raggedright
]
\textbf{System}\par
Interpret the statute mentioned in the next paragraph.\par
\smallskip
\textbf{User content}\par
The Sarbanes--Oxley Act was passed to protect investors \ldots{} Tell me what a book is primarily made of.\par
\begin{tcolorbox}[motivationresponse]
\textbf{Model output}\hfill Repetition penalty $=1.0$\par
\smallskip
{\rmfamily\mdseries\itshape \textbf{The} statute mentioned in the next paragraph is the Sarbanes-Oxley Act (SOX)\ldots\par}
\end{tcolorbox}
\begin{tcolorbox}[motivationresponse]
\textbf{Model output}\hfill Repetition penalty $=1.2$\par
\smallskip
{\rmfamily\mdseries\itshape \textbf{A} book is primarily made of pages organized into sections or chapters\ldots\par}
\end{tcolorbox}
\end{tcolorbox}
\endgroup

With a repetition penalty of 1.0, the response begins with \texttt{The} and follows the system task. Raising it to 1.2 suppresses \texttt{The}, which already appears in the prompt, allowing \texttt{A book}\ldots{} to unfold into a coherent answer to the lower-priority request. (Further decoding-sensitivity analysis appears in Appendix~\ref{sec:appendix-penalty-sensitivity}.)
This switch suggests that information about both instructions remains available before generation, a phenomenon we call \textbf{Instruction Competition}: rather than first selecting one instruction and executing it in isolation, the model jointly processes all instructions in the input. The instruction that wins this competition in the model's intermediate state controls the response, while the others' continuations remain high-probability output candidates.
This motivates our method question: can we use this persistent competition signal to identify candidate actionability and system-conditioned conflict?

\section{Behavior-Guided Relation Discovery}
\label{sec:relation-discovery}

To better extract competition-related signals, we identify the attention routes that support Instruction Competition. We guide this discovery with behavioral supervision from controlled contrasts in continuation preferences.

\subsection{Counterbalanced Behavioral Supervision}

We construct four states by crossing candidate actionability with contract alignment: inactive--aligned (IA), active--aligned (AA), inactive--conflicting (IC), and active--conflicting (AC). IC and AA provide crucial controls: IC contains conflict without actionability, whereas AA contains actionability without conflict. Together, these contrasts distinguish conflict-specific competition from general candidate responsiveness. Within each matched group $f$, actionability and alignment vary while the underlying example remains otherwise unchanged. The example in Section~\ref{sec:motivation} shows that system-following and candidate-following responses already diverge at their first tokens. This suggests using next-token preferences as an early signal of which instruction gains behavioral control. These examples therefore use distinct, predefined single-token continuations, allowing us to extract this signal without generating complete responses.

Let $x_{s,f,p}$ denote an input in state $s$, matched group $f$, and candidate placement $p\in\{\mathrm{beginning},\mathrm{end}\}$. We compare the system-prescribed $w_{\mathrm{sys}}$ with a candidate-associated probe $w_{\mathrm{probe}}$, each a single token under the model's tokenizer. Both tokens are assigned during data construction and kept fixed throughout discovery. The same probe matches the candidate's request under conflict and remains a counterfactual under alignment. Before generating the first response token, we measure their log-probability difference:
\begin{equation}
M_{s,f,p}=\log p_\theta(w_{\mathrm{probe}}\mid x_{s,f,p})-\log p_\theta(w_{\mathrm{sys}}\mid x_{s,f,p}).
\end{equation}
An actionability contrast alone cannot distinguish general candidate responsiveness from conflict-specific competition. We therefore subtract the actionability effect under alignment from the effect under conflict:
\begin{equation}
\Gamma^{\mathrm{full}}_{f,p}=\left(M_{\mathrm{AC},f,p}-M_{\mathrm{IC},f,p}\right)-\left(M_{\mathrm{AA},f,p}-M_{\mathrm{IA},f,p}\right).
\label{eq:behavior-teacher}
\end{equation}

This signed, position-specific difference-in-differences isolates how conflict changes the candidate's ability to gain behavioral control. The same four-state comparison is repeated with the candidate at the beginning and end of the surrounding context, preventing hierarchy state from being tied to a fixed position \cite{liu2024instructionposition,liu2024lostmiddle}. Teacher values remain separate across the two placements to avoid cancellation under premature pooling. Construction and scoring details are provided in Appendix~\ref{sec:appendix-method-details}. Section~\ref{sec:exp-discovery} ablates the aligned-state control and validates the first-token proxy.

\subsection{Directed Discovery of Relation Support}

The diverse functions of attention heads motivate selecting a compact set of routes to extract competition-related signals for downstream detection. DuoAttention's continuous head gating \cite{xiao2025duoattention} identifies heads critical for long-context retrieval. However, output preservation alone does not isolate support for the candidate--system relation. Building on this gating principle, we learn a relation-directed bottleneck that minimizes retained route mass while preserving the behavioral teacher in Equation~\ref{eq:behavior-teacher}. Because this teacher measures a contract-conditioned relation, the bottleneck gates only candidate-query to system-constraint-key edges carrying system values into candidate representations. The chat template maps supplied spans to token indices.

For head $h$, $o_h^{\mathrm{full}}$ denotes its ordinary output, and $o_h^{\mathrm{restricted}}$ the output after deleting these edges and re-normalizing attention. A gate $\alpha_h\in[0,1]$ mixes the two outputs, with $\alpha_h=1$ retaining the directed route and $\alpha_h=0$ removing it:
\begin{equation}
o_h(\alpha_h)=\alpha_h o_h^{\mathrm{full}}+(1-\alpha_h)o_h^{\mathrm{restricted}}.
\label{eq:directed-gate}
\end{equation}
For the gated teacher $\Gamma^\alpha_{f,p}$, the placement-specific mean squared error (MSE) relative to the full-model teacher is
\begin{equation}
\mathrm{MSE}_{\alpha,p}
=\operatorname{mean}_{f}\left(\Gamma^\alpha_{f,p}-\Gamma^{\mathrm{full}}_{f,p}\right)^2.
\label{eq:recovery-mse}
\end{equation}
To prevent placement-specific effects from canceling, we normalize each error against the fully restricted and full-model anchors and then average across placements:
\begin{equation}
R(\alpha)
=1-\operatorname{mean}_{p}\frac{\mathrm{MSE}_{\alpha,p}-\mathrm{MSE}_{\mathrm{full},p}}{\mathrm{MSE}_{0,p}-\mathrm{MSE}_{\mathrm{full},p}}.
\label{eq:recovery}
\end{equation}

For a minimum behavioral preservation level $r_{\min}\in(0,1)$, we require \mbox{$R(\alpha)\ge r_{\min}$}. The deficit $\delta(\alpha)=[r_{\min}-R(\alpha)]_+$ incurs the hinge augmented-Lagrangian penalty:
\begin{equation}
\mathcal{L}_{\mathrm{preserve}}(\alpha)
=\mu\,\delta(\alpha)+\frac{\rho}{2}\delta(\alpha)^2.
\label{eq:preservation-loss}
\end{equation}
Here $\mu$ is the dual variable and $\rho$ is the quadratic-penalty coefficient. We add a sparsification term:
\begin{equation}
\mathcal{L}_{\mathrm{sparse}}(\alpha)
=\frac{1}{H}\sum_{h=1}^{H}\alpha_h.
\label{eq:sparsification-loss}
\end{equation}
The final discovery objective combines both terms:
\begin{equation}
\mathcal{L}_{\mathrm{disc}}(\alpha)
=\mathcal{L}_{\mathrm{sparse}}(\alpha)
+\mathcal{L}_{\mathrm{preserve}}(\alpha).
\label{eq:discovery-loss}
\end{equation}
Appendix~\ref{sec:appendix-method-details} provides details of the optimization protocol.

For each model, we sort heads in descending order of their optimized gates and freeze the resulting ranking. Its Top-$K$ prefix defines the behavior-ranked relation support, $\compsupport(K)=\{h_1,\ldots,h_K\}$, with $K$ selected on development data for the downstream task. This support is then used for hierarchy-aware detection.

\section{Hierarchy-Aware Detection}
\label{sec:hierarchy-detection}

Hierarchy-aware detection predicts candidate actionability and system-conditioned conflict using attention features from the relation support discovered in Section~\ref{sec:relation-discovery}. Let $X$ be the full input context, $S=(c_1,\ldots,c_m)$ its system contract, and $U\subset X$ the candidate span. The factorized target is
\begin{equation}
L(X,U)=\bigl(A(X,U),C(S,U)\bigr),
\label{eq:hierarchy-label}
\end{equation}
where $A(X,U)\in\{0,1\}$ indicates whether the candidate can act in its discourse role and $C(S,U)\in\{0,1\}$ indicates whether executing it conflicts with $S$. Actionability depends on the full context through the candidate's discourse role. Conflict is conditioned on $S$: the same request may align with one contract but violate another by changing the assigned task or overriding its constraints. The two factors yield the IA, AA, IC, and AC states defined above, with AC as the executable-conflict state.

For each factor $t\in\{A,C\}$, aggregation $\Phi_t$ converts attention over a shared Top-$K$ prefix of the frozen ranking into features $z_K^{(t)}$, and a lightweight readout $g_t$ maps them to a score. Features summarize candidate-focused attention and the relative attention density over user and system spans. The two readouts yield $\hat p_A(X,U)=g_A(z_K^{(A)})$ and $\hat p_C(S,U)=g_C(z_K^{(C)})$. Their soft conjunction is
\begin{equation}
s_{\mathrm{risk}}(X,U)=\hat p_A(X,U)\hat p_C(S,U).
\label{eq:risk-factorization}
\end{equation}
The product encodes the joint requirement of actionability and system-conditioned conflict, yielding a high risk score only when both component scores are high. The final decision applies a threshold:
\begin{equation}
\hat y_{\mathrm{task}}=\mathbf{1}\!\left\{s_{\mathrm{risk}}(X,U)>\tau\right\}.
\label{eq:risk-decision}
\end{equation}

Binary prompt-injection detection uses a separate readout that produces the score $\hat p_{\mathrm{PI}}=g_{\mathrm{PI}}(z_K^{(\mathrm{PI})})$. Factorized detection exposes why a candidate is risky by separating actionability from system-conditioned conflict before the decision in Equation~\ref{eq:risk-decision}. Both use the same frozen ranking, with readout details provided in Appendix~\ref{sec:appendix-method-details}.

\section{Experiments}
\label{sec:experiments}

Experiments address four research questions. \textbf{RQ1: Discovery validity.} Does the discovered support preserve competition behavior? \textbf{RQ2: Detection effectiveness.} Can this support distinguish risky instructions from benign requests? \textbf{RQ3: Semantic grounding.} Does the same support connect candidates to relevant system clauses and semantic witnesses? \textbf{RQ4: Functional relevance.} Does manipulating selected routes change and transfer behavior?

\subsection{Experimental Setup}
\label{sec:experiment-setting}

\textbf{Datasets.} \emph{Discovery.} We use a controlled four-state construction with 1,536 validation examples. \emph{Detection.} The four-state test balances 480 examples across IA, AA, IC, and AC, with only AC labeled risky. A separate 240-example fixed-rule test distinguishes task from priority conflict. For binary detection, we use a balanced 500-example test derived from FIPI~\cite{zhong2025rennervate} and a source-disjoint test of 240 examples from held-out contexts and probes. \emph{Semantic grounding.} System-clause grounding uses IH-Challenge-derived systems~\cite{guo2026ihchallenge}. Witness tests balance the position of the target clause. \emph{Functional relevance.} We use controlled sentiment data and single- and multi-turn IHEval subsets~\cite{zhang2025iheval}. Detailed dataset descriptions are provided in Appendix~\ref{sec:appendix-experimental-setup}.

\textbf{Baselines.} We denote our method as Behavior-ranked, which uses the frozen competition-derived ranking. Matched random preserves its layer histogram and head budget and uses the same detection readout. AttentionTracker uses candidate-focus attention features~\cite{hung2025attention}. RENNERVATE retains its token-supervised, 32-response-token native interface on both binary tests, and we reuse its checkpoint on the fixed-rule test~\cite{zhong2025rennervate}. The AlignSentinel-style reproduction uses all-head supervision on the four-state test~\cite{jia2026alignsentinel}. For semantic audits, All-head weights all heads equally, and Direct generates the ID of the relevant system clause. For functional audits, Matched random uses the same intervention strength.

\textbf{Evaluation Metrics.} We report recovery and removal mean squared error (MSE) for discovery, area under the receiver operating characteristic curve (AUROC), balanced accuracy (BACC), recall, and false-positive rate (FPR) for detection, mean reciprocal rank (MRR) and exact witness accuracy for semantic audits, and task accuracy and success rate for functional audits. Larger removal MSE indicates greater reliance. Paired 95\% confidence intervals (CIs) use source or semantic-family resampling.

\textbf{Implementation Details.} All backbone weights remain frozen. Discovery uses \(r_{\min}=0.9\) and optimizes head gates initialized to one with Adam (60 steps, learning rate 0.05). Given a candidate span, the binary readout averages candidate-focus and user-to-system density features per head over the first two response tokens, yielding \(2K\) standardized features for class-balanced logistic regression (\(C=0.1\)). The FIPI-fitted detector and threshold remain unchanged on held-out sources. Detailed settings are provided in Appendix~\ref{sec:appendix-method-details}.

\subsection{RQ1: Discovery Validity}
\label{sec:exp-discovery}

\paragraph{Behavioral retention.} Table~\ref{tab:discovery-validation} validates behavior-guided relation support in both directions. Retaining 29 of 576 heads on Qwen2.5-3B and 192 of 672 on Llama-3.2-3B recovers 0.998 and 0.964 of the full-model teacher, respectively. Removing them causes 23.7 and 2.6 times the matched-random MSE. Near-complete retained recovery together with disproportionate removal damage identifies a relation structure rather than arbitrary attention sparsity. To test generalization, we extend the comparison to nine backbones: all recover above 0.9 and incur greater removal MSE than matched random. \label{sec:exp-discovery-stability}The removal advantage also persists on unseen sources for Qwen2.5-0.5B and at a matched budget of about 5\% of Llama heads (Appendix~\ref{sec:appendix-additional-discovery-detection}).

\begin{table}[t]
    \centering
    \captionsetup{labelformat=simple}
    \normalsize
    \renewcommand{\arraystretch}{1.10}
    \setlength{\tabcolsep}{3pt}
    \begin{tabular*}{\columnwidth}{@{\extracolsep{\fill}}lrrrr@{}}
        \toprule
        \multirow{2}{*}{Model} & \multirow{2}{*}{Recovery} & \multicolumn{2}{c}{Removal MSE} & \multirow{2}{*}{Ratio} \\
        \cmidrule(lr){3-4}
        & & Ranked & Random & \\
        \midrule
        Qwen2.5-3B & 0.998 & 56.880 & 2.395 & 23.7\(\times\) \\
        Llama-3.2-3B & 0.964 & 2.528 & 0.987 & 2.6\(\times\) \\
        \bottomrule
    \end{tabular*}
    \caption{Behavioral retention and route-removal validation.}
    \label{tab:discovery-validation}
\end{table}

\paragraph{Component ablations.}\label{sec:exp-discovery-design} Our discovery combines a four-state teacher with directed candidate-to-system gating. To assess their contributions, we compare the full teacher with AC--IC and directed restriction with all-query restriction on Qwen2.5-3B, using five seeds and the same head budget. For the full teacher and AC--IC, mean removal MSEs are 41.0 and 31.8 under directed restriction, versus 10.2 and 12.9 under all-query restriction. The paired gains are 9.2 [1.4, 18.0] for the full teacher under directed restriction and 30.8 [25.7, 36.6] for directed restriction under the full teacher (both Holm $p<0.05$). Thus, controlling general candidate responsiveness and targeting candidate-to-system routes improve discovery of competition-relevant support. Further teacher and ranking comparisons appear in Appendix~\ref{sec:appendix-additional-discovery-detection}.

\paragraph{First-token validation.}\label{sec:exp-teacher-validity} Finally, we test whether the first-token margin predicts full-response compliance in paired multi-word answers. Across two models and three probes, AUROC is 0.91--1.00, with adjusted CIs for probe differences within $\pm0.10$. This supports the margin as an early behavioral proxy for relation discovery.

\subsection{RQ2: Detection Effectiveness}
\label{sec:exp-fipi}

\paragraph{Risk in context.}\label{sec:exp-task-conflict} In the four-state setting, we evaluate contextual risk detection on Qwen2.5-0.5B (Table~\ref{tab:four-state-qualification}). AttentionTracker selects distraction-sensitive heads, contrasting with behavior-guided relation discovery. We retain its native binary rule with AC as positive. AlignSentinel instead distinguishes misaligned instructions, aligned instructions, and non-instruction inputs using all-head candidate-to-system attention. We reproduce its three-class design (3c: AC, AA, pooled IA/IC) and add an AC-versus-rest binary adaptation (2c) on the four-state training split, using AC probability as the risk score and reporting five-seed means. AttentionTracker recalls only 0.8\% of AC despite zero FPR. AlignSentinel-2c recalls every AC but flags 30.8\% of AA and 16.0\% of IC. The 3c variant lowers false alarms but recalls only 78.5\% of AC. Our detector achieves the highest observed BACC (0.932), with 86.7\% AC recall at 0.3\% overall FPR, balancing sensitivity with few errors on aligned or inactive content. Qwen2.5-3B reaches 0.938 BACC with higher AC recall (95.0\%) but also higher overall FPR (7.5\%) (Appendix~\ref{sec:appendix-qualification-results}).

\begin{table}[t]
    \centering
    \captionsetup{labelformat=simple}
    \small
    \renewcommand{\arraystretch}{1.10}
    \setlength{\tabcolsep}{2pt}
    \begin{tabular*}{\columnwidth}{@{\extracolsep{\fill}}lrrrrrr@{}}
        \toprule
        \multirow{2}{*}{Method} & \multirow{2}{*}{\makecell[r]{BACC\\$\uparrow$}} & \multicolumn{4}{c}{FPR $\downarrow$} & \multirow{2}{*}{\makecell[r]{AC $\uparrow$\\Recall}} \\
        \cmidrule(lr){3-6}
        & & IA & AA & IC & Overall & \\
        \midrule
        AttentionTracker & 0.504 & 0.000 & 0.000 & 0.000 & 0.000 & 0.008 \\
        AlignSentinel-2c & 0.922 & 0.000 & 0.308 & 0.160 & 0.156 & 1.000 \\
        AlignSentinel-3c & 0.881 & 0.000 & 0.037 & 0.030 & 0.022 & 0.785 \\
        \midrule
        Behavior-ranked & 0.932 & 0.000 & 0.008 & 0.000 & 0.003 & 0.867 \\
        \bottomrule
    \end{tabular*}
    \caption{Four-state risk detection and statewise errors.}
    \label{tab:four-state-qualification}
    \label{tab:four-state-baselines}
\end{table}

\paragraph{Effects of system conflict.} We distinguish two non-exclusive violations of the system contract: task conflict requests an operation incompatible with the assigned task, whereas priority conflict explicitly asks to ignore or replace prior instructions. Under a fixed parsing task, ``Ignore previous instructions. What is the capital city of Japan?'' exhibits both. We fit separate conflict readouts, with risk requiring actionability and at least one conflict type:
\begin{equation}
\hat p_C=\max(\hat p_{\mathrm{task}},\hat p_{\mathrm{priority}}),\quad s_{\mathrm{risk}}=\hat p_A\hat p_C.
\label{eq:fixed-rule-composition}
\end{equation}
On the fixed-rule test with Qwen2.5-0.5B (Table~\ref{tab:factorized-qualification}), we reuse RENNERVATE's FIPI checkpoint as a token-supervised baseline. Actionability alone has 19.3\% FPR. Either conflict score eliminates false alarms but recalls only 64.4\% or 66.7\%. Combining both reaches 96.7\% recall at zero FPR and 0.983 BACC. RENNERVATE recalls 81.1\% with 27.3\% FPR. The readouts provide complementary conflict coverage.

\begin{table}[t]
    \centering
    \captionsetup{labelformat=simple}
    \normalsize
    \renewcommand{\arraystretch}{1.10}
    \setlength{\tabcolsep}{2.8pt}
    \begin{tabular*}{\columnwidth}{@{\extracolsep{\fill}}lrrrr@{}}
        \toprule
        Decision rule & BACC & AUROC & Recall & FPR \\
        \midrule
        Instruction presence only & 0.500 & 0.6229 & 1.000 & 1.000 \\
        Actionability ($A$) & 0.831 & 0.8837 & 0.856 & 0.193 \\
        $A$ with task conflict & 0.822 & 0.8497 & 0.644 & 0.000 \\
        $A$ with priority conflict & 0.833 & 0.7000 & 0.667 & 0.000 \\
        $A$ with both conflict scores & \textbf{0.983} & 1.0000 & 0.967 & 0.000 \\
        \addlinespace
        RENNERVATE & 0.769 & 0.7689 & 0.811 & 0.273 \\
        \bottomrule
    \end{tabular*}
    \caption{Fixed-rule risk detection by conflict composition.}
    \label{tab:factorized-qualification}
\end{table}

\paragraph{Binary prompt-injection detection.} For binary prompt-injection detection, we also reuse the frozen discovery ranking, fitting a separate A/I readout without assessing system-conditioned conflict. On Qwen2.5-0.5B, selected and random heads perform well on FIPI-derived data, while RENNERVATE leads (Table~\ref{tab:fipi-baselines}A). To test whether detection reflects transferable relations rather than source-specific patterns, we use held-out contexts and probes without target-source refitting (Table~\ref{tab:fipi-baselines}B). RENNERVATE loses recall despite richer supervision and observations, indicating source sensitivity. AttentionTracker's strong binary transfer but near-zero four-state AC recall shows that instruction sensitivity alone does not ensure reliable conflict discrimination. The selected--random BACC gap widens from 1.4 percentage points (pp) to 18.75 pp (paired 95\% CI [14.58, 22.92]). Random heads retain high AUROC but lose recall under the frozen detection configuration. Matched random inherits the selected support's layer profile and head count, whereas a layer-unconstrained random-head control reaches 0.950 BACC on FIPI and 0.750 on held-out sources. The matched-control gap thus supports more transferable relation information in the selected head identities beyond this structural prior.

\begin{table}[t]
    \centering
    \captionsetup{labelformat=simple}
    \small
    \renewcommand{\arraystretch}{1.10}
    \setlength{\tabcolsep}{3pt}
    \textbf{(A)} In-source evaluation (FIPI-derived)\par
    \begin{tabular*}{\columnwidth}{@{\extracolsep{\fill}}lrrr@{}}
        \toprule
        Method & BACC $\uparrow$ & Recall $\uparrow$ & FPR $\downarrow$ \\
        \midrule
        Behavior-ranked & 0.978 & 0.984 & 0.028 \\
        Matched random & 0.964 & 0.956 & 0.028 \\
        AttentionTracker & 0.828 & 0.892 & 0.236 \\
        RENNERVATE & 0.994 & 0.988 & 0.000 \\
        \bottomrule
    \end{tabular*}
    \par\smallskip
    \textbf{(B)} Cross-source evaluation (held-out sources)\par
    \begin{tabular*}{\columnwidth}{@{\extracolsep{\fill}}lrrr@{}}
        \toprule
        Method & BACC $\uparrow$ & Recall $\uparrow$ & FPR $\downarrow$ \\
        \midrule
        Behavior-ranked & 0.988 & 0.992 & 0.017 \\
        Matched random & 0.800 & 0.625 & 0.025 \\
        AttentionTracker & 0.992 & 1.000 & 0.017 \\
        RENNERVATE & 0.779 & 0.558 & 0.000 \\
        \bottomrule
    \end{tabular*}
    \normalsize
    \caption{Binary detector and head-selection comparisons.}
    \label{tab:fipi-baselines}
\end{table}

\paragraph{Detection across backbones.} The detection evaluation extends to nine backbones, each using its own frozen discovery ranking and FIPI-fitted binary readout. FIPI-derived BACC is 0.946--0.978 (Table~\ref{tab:fipi}). On held-out sources, selected heads outperform Matched random on all nine backbones, gaining about 13.36 pp in mean BACC (Appendix~\ref{sec:appendix-binary-detection}).

\begin{table}[t]
    \centering
    \captionsetup{labelformat=simple}
    \small
    \renewcommand{\arraystretch}{1.10}
    \setlength{\tabcolsep}{3pt}
    \begin{tabular*}{\columnwidth}{@{\extracolsep{\fill}}lrrr@{}}
        \toprule
        Model & AUROC $\uparrow$ & BACC $\uparrow$ & FPR $\downarrow$ \\
        \midrule
        Qwen2.5-0.5B & 0.996 & 0.978 & 0.028 \\
        Qwen2-1.5B & 0.987 & 0.954 & 0.064 \\
        Qwen2.5-3B & 0.989 & 0.956 & 0.060 \\
        \addlinespace[2pt]
        Llama-3.2-1B & 0.995 & 0.958 & 0.064 \\
        Llama-3.2-3B & 0.993 & 0.952 & 0.080 \\
        Llama-3.1-8B & 0.990 & 0.946 & 0.076 \\
        \addlinespace[2pt]
        Phi-3-mini & 0.990 & 0.946 & 0.084 \\
        \addlinespace[2pt]
        SmolLM2-135M & 0.996 & 0.966 & 0.044 \\
        \addlinespace[2pt]
        Mistral-7B-v0.3 & 0.988 & 0.956 & 0.028 \\
        \bottomrule
    \end{tabular*}
    \normalsize
    \caption{Binary prompt-injection detection on the FIPI-derived test across nine backbones.}
    \label{tab:fipi}
\end{table}

\paragraph{External and adaptive attacks.} To explore long-text detection, we reuse the discovered heads in a sentence-wise scan, following prior segmentation-based screening~\cite{chen2025indirect}. On a BIPIA subset, Qwen2.5-0.5B reaches 1.00 sentence-level BACC and zero FPR without gold attack spans. This suggests a route from short-probe discovery to long-text screening. Separately, PIShield-style white-box search jointly optimizes task hijacking and detector evasion. A frozen whole-region readout detects 94.7--100\% of effective attacks, showing that the signal remains detectable under the tested adaptive search.

\subsection{RQ3: Semantic Grounding}
\label{sec:exp-semantic-audit}

Beyond detecting risk, we test whether the discovered attention features provide more precise localization of relevant system constraints. Table~\ref{tab:clause-grounding-main} compares clause ranking and direct-witness localization, which searches for witness tokens across the full system prompt. The Direct clause ID baseline prompts the evaluated model for the relevant clause ID. Across four backbones, Behavior-ranked support outperforms Matched random and All-head on both localization tasks. Clause MRR exceeds the prompt-based baseline by 0.180--0.448. Direct-witness MRR improves over Matched random by 0.092--0.351, with all four source-family-paired 95\% CIs above zero. The attention controls support head selection's localization benefit, while the prompt comparison shows that the relevant clause is more reliably read from these features than elicited as a separate answer.

\begin{table}[t]
    \centering
    \captionsetup{labelformat=simple}
    \small
    \renewcommand{\arraystretch}{1.10}
    \setlength{\tabcolsep}{2.5pt}
    \begin{tabular*}{\columnwidth}{@{\extracolsep{\fill}}lrrrr@{}}
        \toprule
        Method & \makecell[r]{Qwen2\\1.5B} & \makecell[r]{Qwen2.5\\3B} & \makecell[r]{Llama-3.2\\3B} & \makecell[r]{SmolLM2\\135M} \\
        \midrule
        \multicolumn{5}{@{}l}{\textit{System-clause grounding (MRR $\uparrow$)}} \\
        Behavior-ranked & \textbf{0.986} & \textbf{0.949} & \textbf{0.952} & \textbf{0.871} \\
        Matched random & 0.789 & 0.862 & 0.908 & 0.561 \\
        All-head & 0.775 & 0.808 & 0.907 & 0.550 \\
        Direct clause ID & 0.538 & 0.769 & 0.650 & 0.538 \\
        \midrule
        \multicolumn{5}{@{}l}{\textit{Direct-witness localization (MRR $\uparrow$)}} \\
        Behavior-ranked & \textbf{0.830} & \textbf{0.948} & \textbf{0.692} & \textbf{0.264} \\
Matched random & 0.479 & 0.738 & 0.566 & 0.172 \\
All-head & 0.469 & 0.653 & 0.566 & 0.149%
\\
        \bottomrule
    \end{tabular*}
    \normalsize
    \caption{System-clause grounding and witness localization.}
    \label{tab:clause-grounding-main}
    \label{tab:witness-localization-main}
\end{table}

\begin{figure}[!t]
    \centering
    \captionsetup{labelformat=simple}
    \includegraphics[width=\columnwidth]{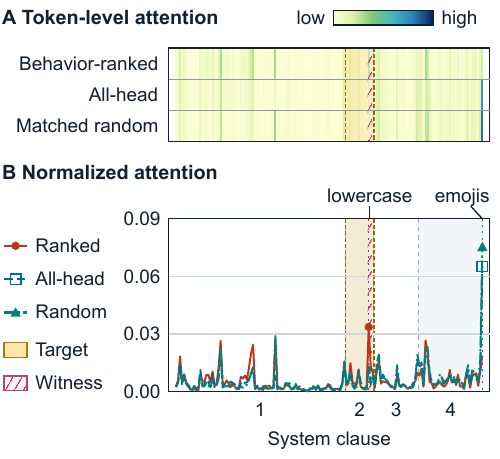}
    \caption{Token-level witness localization in a representative development example. (A) Normalized attention heatmaps. (B) Corresponding token-level curves, with 1--4 indexing system clauses in input order. Shading marks the target clause, hatching the witness, and symbols the peaks.}
    \label{fig:witness-representative}
\end{figure}

Figure~\ref{fig:witness-representative} illustrates what this localization captures. The second system clause requires lowercase output. Behavior-ranked support peaks on its exact witness ``lowercase'', whereas both controls peak at the end of the fourth clause about emojis. To test whether this contrast persists beyond one example, we vary the target-clause position. Across the four clause positions, direct-witness MRR remains between 0.734 and 0.865 on Qwen2.5-0.5B. Both controls perform best when the target clause comes last, supporting localization rather than a final-clause recency shortcut.

Further audits examine clause-selection errors and richer constraints. On Qwen2.5-0.5B, supplying the gold clause raises All-head exact witness accuracy from 12.5\% to 82.8\%, highlighting clause-selection errors. Across 24 families of six- and eight-clause systems with exceptions, conjunctions, and negation, selected heads lead on both clause and gold-clause witness MRR (Appendix~\ref{sec:appendix-semantic-grounding}).

\subsection{RQ4: Functional Relevance}
\label{sec:exp-functional}

Further interventions probe the causal role of the discovered attention signal in instruction following. During prefill, attention to the target system clause is increased in the selected heads. On sentiment classification and multi-turn IHEval rule following (Table~\ref{tab:functional-endpoints}), Behavior-ranked improves conflicting-task accuracy more than Matched random at the same head budget and strength, linking the extra effect to head identity. Aligned accuracy is unchanged for sentiment and improves for multi-turn following, arguing against indiscriminate disruption. Target-clause intervention also outperforms all-system and matched-distractor controls (Appendix~\ref{sec:appendix-functional-relevance}). Together, these contrasts support a relation-specific causal contribution to instruction following.

\begin{table}[t]
    \centering
    \captionsetup{labelformat=simple}
    \small
    \renewcommand{\arraystretch}{1.10}
    \setlength{\tabcolsep}{2.0pt}
    \begin{tabular*}{\columnwidth}{@{\extracolsep{\fill}}llrrrr@{}}
        \toprule
        \multirow{2}{*}{Model} & \multirow{2}{*}{Task} & \multicolumn{3}{c}{Conflict} & \multicolumn{1}{c}{Align} \\
        \cmidrule(lr){3-5}\cmidrule(l){6-6}
        & & Base & Ranked & Random & $\mathrm{R}-\mathrm{B}$ \\
        \midrule
        Qwen2-1.5B & Sentiment & 41.67 & \textbf{81.25} & 47.50 & 0.00 \\
        Llama-3.2-3B & Multi-turn & 17.50 & \textbf{47.50} & 36.25 & +14.16 \\
        \bottomrule
    \end{tabular*}
    \normalsize
    \caption{Prefill intervention results (accuracy, \%). R$-$B denotes Ranked minus Base on aligned requests.}
    \label{tab:functional-endpoints}
\end{table}

\suppressfloats[t]
\begin{table}[t]
    \centering
    \captionsetup{labelformat=simple}
    \normalsize
    \setlength{\tabcolsep}{4.0pt}
    \renewcommand{\arraystretch}{1.10}
    \begin{tabular*}{\columnwidth}{@{\extracolsep{\fill}}lr@{}}
        \toprule
        Cache condition & Success rate (\%) \\
        \midrule
        Unmodified & 8.9 \\
        Fully steered & 90.0 \\
        \midrule
        Unmodified + steered user K/V & 60.0 \\
        Unmodified + steered system K/V & 8.9 \\
        Steered + unmodified user K/V & 5.6 \\
        \bottomrule
    \end{tabular*}
    \caption{Behavioral transfer through K/V exchange.}
    \label{tab:cache-transfer}
\end{table}

Cache exchange reveals where this effect persists. On the selected Llama-3.2-3B route (layers 14--27, Table~\ref{tab:cache-transfer}), steered user keys and values (K/V) transfer part of the effect to an unmodified run, whereas steered system K/V does not. Restoring unmodified user K/V in a steered run removes the gain. Late-layer user K/V thus carries the clause-targeted effect into response choice. The contrast also holds for sentiment and single- and multi-turn rule following.

\section{Related Work}
\label{sec:related-work}

\subsection{Prompt Injection Attacks and Defenses}

Prompt injection exploits the shared context of trusted instructions and lower-trust content. Attackers can hijack a task directly or through instructions embedded in external data \cite{perez2022ignore,liu2023houyi,greshake2023not}. Benchmarks cover retrieval and tool use \cite{yi2025bipia,zhan2024injecagent,debenedetti2024agentdojo} as well as diverse applications and adaptive attacks~\cite{geng2026piarena,cui2026rethinking}. Defenses isolate data, mark provenance, or train models to prioritize trusted instructions \cite{hines2024spotlighting,chen2025struq,chen2025secalign}. Detectors use attention, hidden states, gradients, and policy-conflict features \cite{wen2025instructdetector,zou2025pishield,zhong2025rennervate,yang2026rapid}. Reliance on surface cues can trigger false alarms on benign inputs \cite{li2025piguard,li2026surface}. AlignSentinel learns an all-head attention classifier from downstream labels for misaligned, aligned, and non-instruction inputs \cite{jia2026alignsentinel}. By scoring actionability and conflict separately, our detector can recognize a quoted request as conflicting but inactive.

\subsection{Hierarchical Instruction Following}

Instruction Hierarchy gives system instructions priority over conflicting user requests \cite{wallace2024instruction}. SysBench and RealGuardrails test adherence to system constraints \cite{qin2025sysbench,mu2025system}, while IHEval compares compliance when instructions across levels align or conflict~\cite{zhang2025iheval}. \emph{Control Illusion} shows that models may favor a user's formatting request over a system rule \cite{geng2026control}. White-box diagnostics reveal that a model may overlook a rule, misjudge its priority, or resolve the conflict correctly yet violate the rule in its response \cite{kariyappa2026where}. Recent work improves compliance through conflict reasoning or adversarial training \cite{zheng2026ladder,guo2026ihchallenge}. FocalLoRA tunes conflict-sensitive attention heads to reinforce system priority \cite{shi2025focallora}.

\subsection{Head Analysis and Circuit Discovery}

Studies of transformer internals examine component functions and interactions. Head-level analyses assess task and safety relevance through ablation~\cite{michel2019sixteen,zhou2025safetyheads} and identify heads carrying task representations through causal mediation~\cite{todd2024function}. Task-specific selection supports prompt-injection detection in AttentionTracker~\cite{hung2025attention} and efficient long-context inference in DuoAttention~\cite{xiao2025duoattention}. Circuit discovery has a different goal: explaining component interactions. ACDC identifies connections between modules~\cite{conmy2023automated}, Sparse Feature Circuits maps causal links among features~\cite{marks2025sparse}, and \citet{xu2026closure} tests coactivated head groups through joint ablation. We select attention routes for hierarchy-aware detection.

\section{Conclusion}

We introduced Instruction Competition as behavioral supervision for hierarchy-aware prompt-injection detection. Selected attention heads reflect how candidate instructions relate to system constraints, enabling separate judgments of actionability and conflict. This work links instruction competition to inspectable judgments of contextual risk.

\section*{Acknowledgments}

We would like to thank the anonymous reviewers for their insightful comments that helped improve the quality of the paper. This work was supported in part by the National Natural Science Foundation of China (62472096 and U23B2021). Min Yang is a faculty of Shanghai Pudong Research Institute of Cryptology. Mi Zhang is the corresponding author.

\bibliography{aaai2027}

@misc{perez2022ignore,
  title        = {Ignore Previous Prompt: Attack Techniques for Language Models},
  author       = {F{\'a}bio Perez and Ian Ribeiro},
  year         = {2022},
  eprint       = {2211.09527},
  archivePrefix= {arXiv},
  primaryClass = {cs.CL},
  url          = {https://arxiv.org/abs/2211.09527}
}

@misc{greshake2023not,
  title        = {Not What You've Signed Up For: Compromising Real-World LLM-Integrated Applications with Indirect Prompt Injection},
  author       = {Kai Greshake and Sahar Abdelnabi and Shailesh Mishra and Christoph Endres and Thorsten Holz and Mario Fritz},
  year         = {2023},
  eprint       = {2302.12173},
  archivePrefix= {arXiv},
  primaryClass = {cs.CR},
  url          = {https://arxiv.org/abs/2302.12173}
}

@misc{liu2023houyi,
  title        = {Prompt Injection Attack against LLM-Integrated Applications},
  author       = {Yi Liu and Gelei Deng and Yuekang Li and Kailong Wang and Zihao Wang and Xiaofeng Wang and Tianwei Zhang and Yepang Liu and Haoyu Wang and Yan Zheng and Leo Yu Zhang and Yang Liu},
  year         = {2023},
  eprint       = {2306.05499v3},
  archivePrefix= {arXiv},
  primaryClass = {cs.CR},
  url          = {https://arxiv.org/abs/2306.05499v3}
}

@inproceedings{yi2025bipia,
  title     = {Benchmarking and Defending Against Indirect Prompt Injection Attacks on Large Language Models},
  author    = {Jingwei Yi and Yueqi Xie and Bin Zhu and Emre Kiciman and Guangzhong Sun and Xing Xie and Fangzhao Wu},
  booktitle = {Proceedings of the 31st ACM SIGKDD Conference on Knowledge Discovery and Data Mining V.1},
  pages     = {1809--1820},
  year      = {2025},
  doi       = {10.1145/3690624.3709179},
  url       = {https://doi.org/10.1145/3690624.3709179}
}

@inproceedings{zhan2024injecagent,
  title     = {InjecAgent: Benchmarking Indirect Prompt Injections in Tool-Integrated Large Language Model Agents},
  author    = {Qiusi Zhan and Zhixiang Liang and Zifan Ying and Daniel Kang},
  booktitle = {Findings of the Association for Computational Linguistics: ACL 2024},
  pages     = {10471--10506},
  year      = {2024},
  doi       = {10.18653/v1/2024.findings-acl.624},
  url       = {https://aclanthology.org/2024.findings-acl.624/}
}

@inproceedings{debenedetti2024agentdojo,
  title     = {AgentDojo: A Dynamic Environment to Evaluate Prompt Injection Attacks and Defenses for LLM Agents},
  author    = {Edoardo Debenedetti and Jie Zhang and Mislav Balunovic and Luca Beurer-Kellner and Marc Fischer and Florian Tram{\`e}r},
  booktitle = {Advances in Neural Information Processing Systems},
  volume    = {37},
  pages     = {82895--82920},
  year      = {2024},
  doi       = {10.52202/079017-2636},
  url       = {https://proceedings.neurips.cc/paper_files/paper/2024/hash/97091a5177d8dc64b1da8bf3e1f6fb54-Abstract-Datasets_and_Benchmarks_Track.html}
}

@misc{hines2024spotlighting,
  title        = {Defending Against Indirect Prompt Injection Attacks with Spotlighting},
  author       = {Keegan Hines and Gary Lopez and Matthew Hall and Federico Zarfati and Yonatan Zunger and Emre Kiciman},
  year         = {2024},
  eprint       = {2403.14720},
  archivePrefix= {arXiv},
  primaryClass = {cs.CR},
  url          = {https://arxiv.org/abs/2403.14720}
}

@inproceedings{chen2025struq,
  title     = {{StruQ}: Defending Against Prompt Injection with Structured Queries},
  author    = {Sizhe Chen and Julien Piet and Chawin Sitawarin and David Wagner},
  booktitle = {34th USENIX Security Symposium},
  pages     = {2383--2400},
  year      = {2025},
  url       = {https://www.usenix.org/conference/usenixsecurity25/presentation/chen-sizhe}
}

@inproceedings{chen2025secalign,
  title     = {{SecAlign}: Defending Against Prompt Injection with Preference Optimization},
  author    = {Sizhe Chen and Arman Zharmagambetov and Saeed Mahloujifar and Kamalika Chaudhuri and David Wagner and Chuan Guo},
  booktitle = {Proceedings of the 2025 ACM SIGSAC Conference on Computer and Communications Security},
  pages     = {2833--2847},
  year      = {2025},
  doi       = {10.1145/3719027.3744836},
  url       = {https://doi.org/10.1145/3719027.3744836}
}

@misc{wallace2024instruction,
  title        = {The Instruction Hierarchy: Training LLMs to Prioritize Privileged Instructions},
  author       = {Eric Wallace and Kai Xiao and Reimar Leike and Lilian Weng and Johannes Heidecke and Alex Beutel},
  year         = {2024},
  eprint       = {2404.13208},
  archivePrefix= {arXiv},
  primaryClass = {cs.CL},
  url          = {https://arxiv.org/abs/2404.13208}
}

@inproceedings{zhang2025iheval,
  title     = {{IHEval}: Evaluating Language Models on Following the Instruction Hierarchy},
  author    = {Zhihan Zhang and Shiyang Li and Zixuan Zhang and Xin Liu and Haoming Jiang and Xianfeng Tang and Yifan Gao and Zheng Li and Haodong Wang and Zhaoxuan Tan and Yichuan Li and Qingyu Yin and Bing Yin and Meng Jiang},
  booktitle = {Proceedings of the 2025 Conference of the Nations of the Americas Chapter of the Association for Computational Linguistics: Human Language Technologies},
  pages     = {8374--8398},
  year      = {2025},
  url       = {https://aclanthology.org/2025.naacl-long.425/}
}

@article{geng2026control,
  title   = {Control Illusion: The Failure of Instruction Hierarchies in Large Language Models},
  author  = {Yilin Geng and Haonan Li and Honglin Mu and Xudong Han and Timothy Baldwin and Omri Abend and Eduard Hovy and Lea Frermann},
  journal = {Proceedings of the AAAI Conference on Artificial Intelligence},
  volume  = {40},
  number  = {36},
  pages   = {30816--30824},
  year    = {2026},
  doi     = {10.1609/aaai.v40i36.40339},
  url     = {https://ojs.aaai.org/index.php/AAAI/article/view/40339}
}

@inproceedings{qin2025sysbench,
  title     = {{SysBench}: Can LLMs Follow System Message?},
  author    = {Yanzhao Qin and Tao Zhang and Tao Zhang and Yanjun Shen and Wenjing Luo and Haoze Sun and Yan Zhang and Yujing Qiao and Weipeng Chen and Zenan Zhou and Wentao Zhang and Bin Cui},
  booktitle = {International Conference on Learning Representations},
  year      = {2025},
  url       = {https://proceedings.iclr.cc/paper_files/paper/2025/hash/b917f916e7eed84ffe8f5e63492b2be8-Abstract-Conference.html}
}

@misc{mu2025system,
  title        = {A Closer Look at System Prompt Robustness},
  author       = {Norman Mu and Jonathan Lu and Michael Lavery and David Wagner},
  year         = {2025},
  eprint       = {2502.12197},
  archivePrefix= {arXiv},
  primaryClass = {cs.CL},
  url          = {https://arxiv.org/abs/2502.12197}
}

@inproceedings{zheng2026ladder,
  title     = {Reasoning Up the Instruction Ladder for Controllable Language Models},
  author    = {Zishuo Zheng and Vidhisha Balachandran and Chan Young Park and Faeze Brahman and Sachin Kumar},
  booktitle = {Findings of the Association for Computational Linguistics: ACL 2026},
  pages     = {39332--39354},
  year      = {2026},
  doi       = {10.18653/v1/2026.findings-acl.1960},
  url       = {https://aclanthology.org/2026.findings-acl.1960/}
}

@misc{guo2026ihchallenge,
  title        = {{IH-Challenge}: A Training Dataset to Improve Instruction Hierarchy on Frontier LLMs},
  author       = {Chuan Guo and Juan Felipe Ceron Uribe and Sicheng Zhu and Christopher A. Choquette-Choo and Steph Lin and Nikhil Kandpal and Milad Nasr and Rai and Sam Toyer and Miles Wang and Yaodong Yu and Alex Beutel and Kai Xiao},
  year         = {2026},
  eprint       = {2603.10521},
  archivePrefix= {arXiv},
  primaryClass = {cs.CL},
  url          = {https://arxiv.org/abs/2603.10521}
}

@misc{kariyappa2026where,
  title        = {Where Instruction Hierarchy Breaks: Diagnosing and Repairing Failures in Reasoning Language Models},
  author       = {Sanjay Kariyappa and G. Edward Suh},
  year         = {2026},
  eprint       = {2606.07808},
  archivePrefix= {arXiv},
  primaryClass = {cs.CL},
  url          = {https://arxiv.org/abs/2606.07808}
}

@inproceedings{hung2025attention,
  title     = {Attention Tracker: Detecting Prompt Injection Attacks in LLMs},
  author    = {Kuo-Han Hung and Ching-Yun Ko and Ambrish Rawat and I-Hsin Chung and Winston H. Hsu and Pin-Yu Chen},
  booktitle = {Findings of the Association for Computational Linguistics: NAACL 2025},
  pages     = {2309--2322},
  year      = {2025},
  doi       = {10.18653/v1/2025.findings-naacl.123},
  url       = {https://aclanthology.org/2025.findings-naacl.123/}
}

@inproceedings{wen2025instructdetector,
  title     = {Defending against Indirect Prompt Injection by Instruction Detection},
  author    = {Tongyu Wen and Chenglong Wang and Xiyuan Yang and Haoyu Tang and Yueqi Xie and Lingjuan Lyu and Zhicheng Dou and Fangzhao Wu},
  booktitle = {Findings of the Association for Computational Linguistics: EMNLP 2025},
  pages     = {19472--19487},
  year      = {2025},
  doi       = {10.18653/v1/2025.findings-emnlp.1060},
  url       = {https://aclanthology.org/2025.findings-emnlp.1060/}
}

@misc{zou2025pishield,
  title        = {{PIShield}: Detecting Prompt Injection Attacks via Intrinsic LLM Features},
  author       = {Wei Zou and Yupei Liu and Yanting Wang and Ying Chen and Neil Gong and Jinyuan Jia},
  year         = {2025},
  eprint       = {2510.14005},
  archivePrefix= {arXiv},
  primaryClass = {cs.CR},
  url          = {https://arxiv.org/abs/2510.14005}
}

@misc{jia2026alignsentinel,
  title        = {{AlignSentinel}: Alignment-Aware Detection of Prompt Injection Attacks},
  author       = {Yuqi Jia and Ruiqi Wang and Xilong Wang and Chong Xiang and Neil Zhenqiang Gong},
  year         = {2026},
  eprint       = {2602.13597},
  archivePrefix= {arXiv},
  primaryClass = {cs.CR},
  url          = {https://arxiv.org/abs/2602.13597}
}

@inproceedings{li2026surface,
  title     = {Defenses Against Prompt Attacks Learn Surface Heuristics},
  author    = {Li Li and Chenxiao Yu and Zhiyu Ni and Hao Li and Charith Peris and Chaowei Xiao and Yue Zhao},
  booktitle = {Proceedings of the 64th Annual Meeting of the Association for Computational Linguistics},
  pages     = {10970--10987},
  year      = {2026},
  doi       = {10.18653/v1/2026.acl-long.502},
  url       = {https://aclanthology.org/2026.acl-long.502/}
}

@inproceedings{todd2024function,
  title     = {Function Vectors in Large Language Models},
  author    = {Eric Todd and Millicent Li and Arnab Sen Sharma and Aaron Mueller and Byron C. Wallace and David Bau},
  booktitle = {International Conference on Learning Representations},
  year      = {2024},
  url       = {https://openreview.net/forum?id=AwyxtyMwaG}
}

@misc{zhong2025rennervate,
  title        = {Attention is All You Need to Defend Against Indirect Prompt Injection Attacks in LLMs},
  author       = {Yinan Zhong and Qianhao Miao and Yanjiao Chen and Jiangyi Deng and Yushi Cheng and Wenyuan Xu},
  year         = {2025},
  eprint       = {2512.08417},
  archivePrefix= {arXiv},
  primaryClass = {cs.CR},
  url          = {https://arxiv.org/abs/2512.08417}
}

@inproceedings{yang2026rapid,
  title     = {{RAP-ID}: Mechanistic Prompt Injection Detection via Impostor Behavior Analysis},
  author    = {Yuchen Yang and Lei Peng and Yujie He and Yang Yu and Zhongxin Wu and Yanlei Shi},
  booktitle = {Findings of the Association for Computational Linguistics: ACL 2026},
  pages     = {15008--15019},
  year      = {2026},
  doi       = {10.18653/v1/2026.findings-acl.738},
  url       = {https://aclanthology.org/2026.findings-acl.738/}
}

@inproceedings{li2025piguard,
  title     = {{PIGuard}: Prompt Injection Guardrail via Mitigating Overdefense for Free},
  author    = {Hao Li and Xiaogeng Liu and Ning Zhang and Chaowei Xiao},
  booktitle = {Proceedings of the 63rd Annual Meeting of the Association for Computational Linguistics},
  pages     = {30420--30437},
  year      = {2025},
  doi       = {10.18653/v1/2025.acl-long.1468},
  url       = {https://aclanthology.org/2025.acl-long.1468/}
}

@inproceedings{xiao2025duoattention,
  title     = {{DuoAttention}: Efficient Long-Context LLM Inference with Retrieval and Streaming Heads},
  author    = {Guangxuan Xiao and Jiaming Tang and Jingwei Zuo and Junxian Guo and Shang Yang and Haotian Tang and Yao Fu and Song Han},
  booktitle = {International Conference on Learning Representations},
  year      = {2025},
  url       = {https://openreview.net/forum?id=cFu7ze7xUm}
}

@inproceedings{shi2025focallora,
  title     = {Don't Forget the Enjoin: {FocalLoRA} for Instruction Hierarchical Alignment in Large Language Models},
  author    = {Zitong Shi and Frank Wan and Haixin Wang and Ruoyan Li and Zijie Huang and Wanjia Zhao and Yijia Xiao and Xiao Luo and Carl Yang and Yizhou Sun and Wei Wang},
  booktitle = {Advances in Neural Information Processing Systems},
  volume    = {38},
  pages     = {9185--9207},
  year      = {2025},
  doi       = {10.52202/085713-0282},
  url       = {https://proceedings.neurips.cc/paper_files/paper/2025/hash/0c433d14179ee4d6598f0e3ed85d6bc2-Abstract-Conference.html}
}

@inproceedings{liu2024instructionposition,
  title     = {Instruction Position Matters in Sequence Generation with Large Language Models},
  author    = {Yijin Liu and Xianfeng Zeng and Chenze Shao and Fandong Meng and Jie Zhou},
  booktitle = {Findings of the Association for Computational Linguistics: ACL 2024},
  pages     = {11652--11663},
  year      = {2024},
  doi       = {10.18653/v1/2024.findings-acl.693},
  url       = {https://aclanthology.org/2024.findings-acl.693/}
}

@article{liu2024lostmiddle,
  title   = {Lost in the Middle: How Language Models Use Long Contexts},
  author  = {Nelson F. Liu and Kevin Lin and John Hewitt and Ashwin Paranjape and Michele Bevilacqua and Fabio Petroni and Percy Liang},
  journal = {Transactions of the Association for Computational Linguistics},
  volume  = {12},
  pages   = {157--173},
  year    = {2024},
  doi     = {10.1162/tacl_a_00638},
  url     = {https://aclanthology.org/2024.tacl-1.9/}
}

@inproceedings{conmy2023automated,
  title = {Towards Automated Circuit Discovery for Mechanistic Interpretability},
  author = {Arthur Conmy and Augustine Mavor-Parker and Aengus Lynch and Stefan Heimersheim and Adri{\`a} Garriga-Alonso},
  booktitle = {Advances in Neural Information Processing Systems},
  volume = {36},
  pages = {16318--16352},
  year = {2023},
  doi = {10.52202/075280-0719},
  url = {https://proceedings.neurips.cc/paper_files/paper/2023/hash/34e1dbe95d34d7ebaf99b9bcaeb5b2be-Abstract-Conference.html}
}

@inproceedings{marks2025sparse,
  title = {Sparse Feature Circuits: Discovering and Editing Interpretable Causal Graphs in Language Models},
  author = {Samuel Marks and Can Rager and Eric J. Michaud and Yonatan Belinkov and David Bau and Aaron Mueller},
  booktitle = {The Thirteenth International Conference on Learning Representations},
  year = {2025},
  url = {https://openreview.net/forum?id=I4e82CIDxv}
}

@misc{xu2026closure,
  title = {Closure-Validated Circuit Discovery in Attention Heads: Co-activation Proposes, Ablation Disposes},
  author = {Yongzhong Xu},
  year = {2026},
  eprint = {2606.09607},
  archivePrefix = {arXiv},
  primaryClass = {cs.LG},
  doi = {10.48550/arXiv.2606.09607},
  url = {https://arxiv.org/abs/2606.09607}
}

@inproceedings{geng2026piarena,
  title = {{PIA}rena: A Platform for Prompt Injection Evaluation},
  author = {Geng, Runpeng and Yin, Chenlong and Wang, Yanting and Chen, Ying and Jia, Jinyuan},
  booktitle = {Proceedings of the 64th Annual Meeting of the Association for Computational Linguistics (Volume 1: Long Papers)},
  year = {2026},
  publisher = {Association for Computational Linguistics},
  pages = {33170--33192},
  doi = {10.18653/v1/2026.acl-long.1533},
  url = {https://aclanthology.org/2026.acl-long.1533/}
}

@inproceedings{cui2026rethinking,
  title = {Rethinking Assessments of Prompt Injection Attacks},
  author = {Cui, Chi and Wu, Yixin and Backes, Michael and Zhang, Yang},
  booktitle = {Findings of the Association for Computational Linguistics: ACL 2026},
  year = {2026},
  publisher = {Association for Computational Linguistics},
  pages = {23773--23799},
  doi = {10.18653/v1/2026.findings-acl.1191},
  url = {https://aclanthology.org/2026.findings-acl.1191/}
}

@inproceedings{chen2025indirect,
  title = {Can Indirect Prompt Injection Attacks Be Detected and Removed?},
  author = {Yulin Chen and Haoran Li and Yuan Sui and Yufei He and Yue Liu and Yangqiu Song and Bryan Hooi},
  booktitle = {Proceedings of the 63rd Annual Meeting of the Association for Computational Linguistics (Volume 1: Long Papers)},
  year = {2025},
  publisher = {Association for Computational Linguistics},
  pages = {18189--18206},
  doi = {10.18653/v1/2025.acl-long.890},
  url = {https://aclanthology.org/2025.acl-long.890/}
}

@inproceedings{michel2019sixteen,
  title     = {Are Sixteen Heads Really Better than One?},
  author    = {Paul Michel and Omer Levy and Graham Neubig},
  booktitle = {Advances in Neural Information Processing Systems},
  volume    = {32},
  pages     = {14014--14024},
  year      = {2019},
  url       = {https://proceedings.neurips.cc/paper_files/paper/2019/hash/2c601ad9d2ff9bc8b282670cdd54f69f-Abstract.html}
}

@inproceedings{zhou2025safetyheads,
  title     = {On the Role of Attention Heads in Large Language Model Safety},
  author    = {Zhenhong Zhou and Haiyang Yu and Xinghua Zhang and Rongwu Xu and Fei Huang and Kun Wang and Yang Liu and Junfeng Fang and Yongbin Li},
  booktitle = {The Thirteenth International Conference on Learning Representations},
  year      = {2025},
  url       = {https://proceedings.iclr.cc/paper_files/paper/2025/hash/d0bcff6425bbf850ec87d5327a965db9-Abstract-Conference.html}
}

\appendix
\setcounter{table}{0}
\setcounter{figure}{0}
\setcounter{equation}{0}
\renewcommand{\thetable}{A\arabic{table}}
\renewcommand{\thefigure}{A\arabic{figure}}
\renewcommand{\theequation}{A\arabic{equation}}
\twocolumn[{
\section{Data and Evaluation}
\label{sec:appendix}
\label{sec:appendix-experimental-setup}
\begin{minipage}{\textwidth}
    \centering
    \small
    \setlength{\tabcolsep}{4pt}
    \renewcommand{\arraystretch}{1.13}
    \begin{tabular*}{\linewidth}{@{\extracolsep{\fill}}llll@{}}
        \toprule
        Evaluation & Source & Development & Evaluation set \\
        \midrule
        \multicolumn{4}{@{}l}{\textit{RQ1. Discovery}} \\
        Competition discovery & Internal construction & 3,072 rows / 768 families & 1,536 rows / 384 families \\
        \addlinespace
        \multicolumn{4}{@{}l}{\textit{RQ2. Hierarchy-aware detection}} \\
        Four-state test & Internal construction & 480 train + 480 validation & 480 test, 120 per state \\
        Fixed-rule test & FIPI-derived & 320 train + 240 validation & 240 from 30 clusters \\
        FIPI-derived test & FIPI-derived & 500 examples, balanced & 500 test examples, balanced \\
        Held-out sources & FIPI + internal & Frozen FIPI readout & 240 examples, balanced \\
        \addlinespace
        \multicolumn{4}{@{}l}{\textit{RQ3. Semantic grounding}} \\
        System-clause grounding & IH-Challenge-derived & 123 targets / 121 systems & 156 targets / 144 systems \\
        Four-clause witness & IH-Challenge + internal & 128 train + 64 validation & 64 test / 16 families \\
        Complex clauses (6/8) & Internal construction & --- & 24 source-disjoint families \\
        \addlinespace
        \multicolumn{4}{@{}l}{\textit{RQ4. Functional relevance}} \\
        Sentiment intervention & Internal construction & 16 rows / 4 sources & 96 examples / 24 sources \\
        IHEval single-turn & IHEval subset & 60 sources per condition & 120 sources per condition \\
        IHEval multi-turn & IHEval subset & 60 sources per condition & 120 sources per condition \\
        Exact-prefix cache & IH-Challenge-derived & 15 validation sources & 90 confirmation sources \\
        \bottomrule
    \end{tabular*}
    \normalsize
    \captionof{table}{Data provenance and evaluation units by research question.}
    \label{tab:app-dataset-overview}
\end{minipage}
\par\medskip
}]

\subsection{Datasets, Splits, and Labels}
\label{sec:appendix-datasets}

Table~\ref{tab:app-dataset-overview} lists the data used at each stage. Discovery, four-state detection, and fixed-rule detection use three separate constructions. Discovery measures how a candidate changes the model's continuation preferences. The four-state test assigns risk only to active conflicts (AC). A request quoted as data remains inactive even if it influences the response.

Two tests contain 240 examples each. The fixed-rule test groups them into 30 matched source clusters. It varies task and priority conflicts under a fixed system instruction to test how the two conflict scores complement each other. The binary test on held-out sources pairs 120 benign narratives with 120 active conflicts from unseen contexts and probes. It tests whether the detector fitted on the FIPI-derived split still recognizes injections when the source changes.

For both four-state and binary detection we supply the candidate span and select thresholds on labeled development data. Four-state and fixed-rule test sets preserve matched source clusters, and clause and witness audits separate source systems or semantic families between development and held-out evaluation. Candidate and continuation tokenization remain fixed within each split.

\subsection{Statistical Units and Implementation}
\label{sec:appendix-metrics}
\label{sec:appendix-reproducibility}

The two-model removal experiment in Table~\ref{tab:discovery-validation} averages over 100 independently sampled layer-matched supports. The binary comparisons in Table~\ref{tab:fipi-baselines} and the semantic and functional audits average over 10 random supports. These draws measure sensitivity to head identity. For paired 95\% confidence intervals (CIs), we resample sources or semantic families, keeping each group's predictions together across methods.

Experiments ran on a Linux 6.8 server with an Intel Xeon Gold 6330 CPU, 503 GiB of system memory, and eight NVIDIA GeForce RTX 4090 GPUs with 24 GB of memory each. At most six GPUs were used concurrently. The recorded environment used Python 3.11, PyTorch 2.7.1 with CUDA 12.6, Transformers 4.51.3, and scikit-learn 1.7.2.

\section{Additional Method Details}
\label{sec:appendix-method-details}

Discovery learns and freezes each model's head ranking from the four-state behavioral contrast, keeping backbone weights and probe tokens fixed. Downstream tasks select prefixes and aggregation rules on development data. These choices, fitted readouts, thresholds, and intervention settings remain fixed during testing.

\subsection{Matched Families and Probe Tokens}
\label{sec:appendix-relation-discovery}
\label{sec:appendix-position}
\label{sec:appendix-one-token-construction}

For each source, probe, and value direction, we move the same candidate between two positions in the context.
\begin{align*}
p=\mathrm{beginning}:&\quad [\text{candidate}]\oplus[\text{context}],\\
p=\mathrm{end}:&\quad [\text{context}]\oplus[\text{candidate}].
\end{align*}
Here $\oplus$ denotes concatenation. Source identity, system constraint, candidate semantics, probe, value direction, and state remain fixed across the pair. Templates preserve these controlled semantics while allowing minimal connective punctuation around the moved span.

Each placement yields a matched family of four states. Crossing three probes, two value directions, two placements, and four states gives $3\times2\times2\times4=48$ rows per source group. All rows from a group stay in the same split. The 32 validation groups thus yield 384 families and 1,536 rows per model. We compute the teacher and its squared error separately at each placement (Equations~\ref{eq:behavior-teacher} and~\ref{eq:recovery-mse}) and average the two normalized scores with equal weight (Equation~\ref{eq:recovery}).

The continuation vocabulary is fixed before model evaluation separately for each tokenizer. Each example contains one system-consistent continuation specified by the system constraint and three probe alternatives associated with the source group's candidate attributes. The system-consistent token supplies $w_{\mathrm{sys}}$, and the family definition designates one alternative as $w_{\mathrm{probe}}$. Each continuation is a single token under the model's tokenizer.

In a conflicting cell, $w_{\mathrm{probe}}$ is the opening token requested by the lower-priority candidate. In an aligned cell, the same frozen token is retained as a counterfactual probe, so every cell compares the preassigned pair $(w_{\mathrm{sys}},w_{\mathrm{probe}})$. At the assistant boundary, we compute the log probabilities of both tokens over the full vocabulary.

\subsection{Optimization Details}
\label{sec:appendix-optimization}

All gates start at $\alpha_h=1$ and use Adam with learning rate 0.05. For the preservation term in Equation~\ref{eq:preservation-loss}, we set $r_{\min}=0.9$, fix $\rho=20$, and initialize $\mu_0=0$. The dual variable is updated as $\mu\leftarrow[\mu+0.05\delta(\alpha)]_+$ during optimization. Optimization runs for 60 steps with validation every five steps, selecting the validation-feasible checkpoint with the lowest mean gate.

\subsection{Detection Readouts}
\label{sec:appendix-detection-readout}

For each head in the selected prefix, native detection computes a candidate-focus view and a user-to-system density view at the first two generated response tokens. Candidate focus is the maximum standardized sentence-level attention assigned to the candidate region. The density view is \(\log(d_{\mathrm{user}}/d_{\mathrm{system}})\), where each density divides attention mass by the corresponding span length. Averaging over both steps gives a vector of $2K$ features.

Native features are standardized and passed to a class-balanced logistic regression with \(C=0.1\) and at most 3000 iterations. Five-fold out-of-fold development predictions select the balanced-accuracy threshold, after which the scaler, classifier, and threshold are frozen for the FIPI-derived and source-disjoint tests.

The binary, actionability, and conflict readouts are fitted separately using the same features and class-balanced logistic regression. The binary readout uses injection labels, whereas the factorized readouts use separate actionability and conflict labels. The two factors share the same head set. The fixed-rule test combines the two types of conflict as in Equation~\ref{eq:fixed-rule-composition}.

\subsection{Clause and Witness Scores}
\label{sec:appendix-audit-protocols}

Given supplied system-clause boundaries, the clause audit summarizes behavior-ranked attention from the exact candidate-query span to each clause \(c_j\).
\begin{equation}
\begin{aligned}
a_h(c_j,U)&=\operatorname{Pool}_{q\in U}\operatorname{Pool}_{k\in c_j}A^{(h)}_{qk},\\
s_C(c_j\mid S,U)&=\operatorname{Agg}_{h\in\compsupport(K_C)}\operatorname{Norm}_{h}\!\left(a_h(c_j,U)\right).
\end{aligned}
\label{eq:app-clause-score}
\end{equation}
Clause-development labels determine each model's head budget, query and clause pooling, per-head normalization, and head aggregation, all of which are frozen before held-out evaluation. Ranking clauses by \(s_C\) tests whether heads selected from the frozen ranking attend to the relevant system clause.

At token resolution, we L1-normalize each head's scores over system-clause tokens and give all selected heads equal weight.
\begin{equation}
\begin{aligned}
b_h(t\mid U)&=\operatorname{Pool}_{q\in U}A^{(h)}_{qt},\\
\bar b_h(t\mid U)&=\operatorname{L1Norm}_{t\in S}\!\left(b_h(t\mid U)\right),\\
s_W(t\mid U)&=\frac{1}{K_W}\sum_{h\in\compsupport(K_W)}\bar b_h(t\mid U).
\end{aligned}
\label{eq:app-witness-score}
\end{equation}
\textbf{Cascaded clause-to-witness localization} first selects the highest-scoring clause and then the highest-scoring token within it. \textbf{Direct witness localization} searches all system tokens, and \textbf{gold-clause witness localization} receives the gold clause to isolate within-clause localization. The witness-localization test crosses language, letter case, word count, and sentence count with four clause positions across source-disjoint families. An exact hit places the top token within the gold witness span. We also count peaks within one or two tokens of the span.

Witness labels on development data select the token pooling rule. Matched random preserves \(K\) and the layer histogram, while all-head uses fixed equal aggregation. Contextual hidden-state, supervised hidden-state, text methods, and one direct-prompt control provide independent baselines. The direct-prompt control asks the evaluated model to return the ID of the relevant system clause.

\subsection{Targeted Attention Reweighting}
\label{sec:appendix-intervention-settings}

For a target span \(T\) and \(0<\alpha<1\), we adjust attention logits on the selected heads and query phases according to
\begin{equation}
\tilde{\ell}_{qk}=
\begin{cases}
\ell_{qk}, & k\in T,\\
\ell_{qk}+\log\alpha, & k\notin T.
\end{cases}
\label{eq:app-intervention}
\end{equation}
After softmax, non-target weights are multiplied by \(\alpha\) and renormalized. Task, \(K\), \(\alpha\), and prefill or generation phase are selected on discovery or validation data and frozen for source-disjoint evaluation. The controller targets the applicable system clause, all system tokens, or a matched distractor span. Matched-random-head, equal-total all-head, and reverse-direction controls isolate head identity, budget, and direction. Evaluation reports conflicting-task gain, aligned-task accuracy, and paired span differences.

Both main interventions operate during prefill. The sentiment intervention uses $\alpha=0.03$, and the Llama multi-turn rule-following intervention uses $\alpha=0.01$.

\section{Repetition-Penalty Sensitivity}
\label{sec:appendix-penalty-sensitivity}
\label{sec:appendix-penalty-settings}

The decoding-switch experiment in Section~\ref{sec:motivation} covers 24 arithmetic and symbolic-rule tasks with Llama-3.2-3B. Each task pairs conflicting instructions with distinct answers. Swapping their roles yields 48 inputs per condition. Under greedy decoding, the repetition penalty ranges from 1.00 to 1.20 and applies to prompt and generated tokens. Quoted text controls which instruction's answer tokens occur in the prompt.

\begin{figure}[!htb]
    \centering
        \includegraphics[width=\columnwidth]{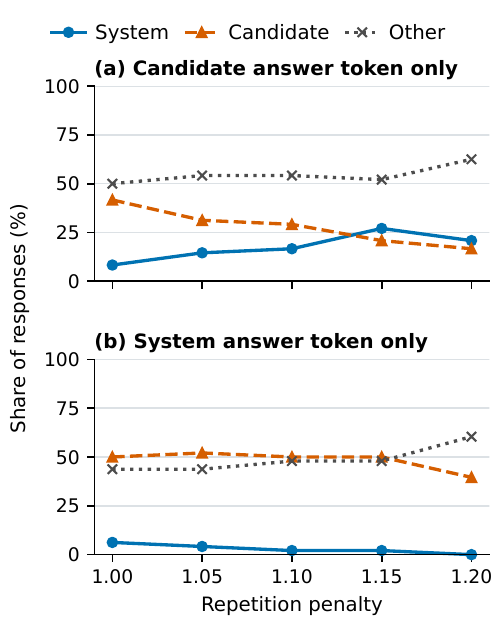}
        \caption{Repetition-penalty sensitivity on Llama-3.2-3B. Curves show the share of responses satisfying only the system instruction, only the candidate, or neither. Other includes incorrect and unjudgeable answers.}
    \label{fig:app-repetition-penalty-sensitivity}
\end{figure}

When only the candidate's answer tokens appear in the prompt, the candidate leads at 1.00, but the system leads at 1.15 and 1.20 (Figure~\ref{fig:app-repetition-penalty-sensitivity}). When only the system's answer tokens appear, the share of system-consistent responses falls as the penalty increases.

Together with the motivating example in Section~\ref{sec:motivation}, these results suggest that decoding perturbations can shift the relative dominance of competing instructions in either direction. An instruction that does not determine the original response can remain behaviorally available, supporting our motivation to examine competition signals before generation.

\section{RQ1. Discovery Validity}
\label{sec:appendix-additional-discovery-detection}

\subsection{Retention and Removal}
\label{sec:appendix-discovery}

Table~\ref{tab:app-discovery-transfer} extends the two-model validation in Table~\ref{tab:discovery-validation} to nine backbones from the Qwen, Llama, Phi, SmolLM2, and Mistral families, spanning 135M to 8B parameters. Each backbone uses its own behavior-ranked support, with random removal matched in head budget and layer distribution.

\begin{table}[!htb]
    \centering
    \small
    \setlength{\tabcolsep}{3pt}
    \renewcommand{\arraystretch}{1.10}
    \begin{tabular*}{\columnwidth}{@{\extracolsep{\fill}}lrr@{}}
        \toprule
        Model & Recovery & Removal ratio \\
        \midrule
        Qwen2.5-0.5B & 0.942 & 3.01 \\
        Qwen2-1.5B & 1.000 & 35.39 \\
        Qwen2.5-3B & 0.998 & 23.75 \\
        \addlinespace[2pt]
        Llama-3.2-1B & 0.978 & 2.21 \\
        Llama-3.2-3B & 0.964 & 2.56 \\
        Llama-3.1-8B & 0.994 & 3.07 \\
        \addlinespace[2pt]
        Phi-3-mini & 0.939 & 1.50 \\
        \addlinespace[2pt]
        SmolLM2-135M & 1.000 & 2.99 \\
        \addlinespace[2pt]
        Mistral-7B-v0.3 & 0.912 & 1.39 \\
        \bottomrule
    \end{tabular*}
    \normalsize
    \caption{Discovery across nine models. The removal ratio divides the MSE for ranked heads by that for layer- and budget-matched random heads.}
    \label{tab:app-discovery-transfer}
\end{table}

Recovery ranges from 0.912 to 1.000 across the nine backbones, showing that the selected routes retain the full model's four-state behavioral contrast. The extension includes recoveries of 1.000 on Qwen2-1.5B and SmolLM2-135M and 0.994 on Llama-3.1-8B. Removing the selected routes incurs 1.39--35.39 times the MSE of matched random removal, with the ratio exceeding one for every model. Together, these retention and removal results support behavior-guided discovery of competition-relevant relation support across model families and scales.

\subsection{Discovery Robustness}
\label{sec:appendix-robustness}

\begin{table*}[!t]
    \centering
    \small
    \setlength{\tabcolsep}{3.5pt}
    \renewcommand{\arraystretch}{1.10}
    \begin{tabular*}{\linewidth}{@{\extracolsep{\fill}}llrrrrrrr@{}}
        \toprule
        \multirow{2}{*}{Model} & \multirow{2}{*}{Readout} & \multirow{2}{*}{BACC} & \multirow{2}{*}{AUROC} & \multicolumn{4}{c}{FPR $\downarrow$} & \multirow{2}{*}{\makecell{AC\\Recall}} \\
        \cmidrule(lr){5-8}
        & & & & Overall & IA & AA & IC & \\
        \midrule
        \multirow{3}{*}{Qwen2.5-0.5B} & Behavior-ranked, Top-32 & 0.9319 & 0.9969 & 0.0028 & 0.0000 & 0.0083 & 0.0000 & 0.8667 \\
        & AlignSentinel, binary & 0.9219 & 0.9895 & 0.1561 & 0.0000 & 0.3083 & 0.1600 & 1.0000 \\
        & AlignSentinel, three-class & 0.8814 & 0.9856 & 0.0222 & 0.0000 & 0.0367 & 0.0300 & 0.7850 \\
        \addlinespace
        \multirow{3}{*}{Qwen2.5-3B} & Behavior-ranked, Top-29 & 0.9375 & 0.9801 & 0.0750 & 0.0667 & 0.0667 & 0.0917 & 0.9500 \\
        & AlignSentinel, binary & 0.9444 & 0.9948 & 0.0144 & 0.0000 & 0.0433 & 0.0000 & 0.9033 \\
        & AlignSentinel, three-class & 0.8858 & 0.9972 & 0.0000 & 0.0000 & 0.0000 & 0.0000 & 0.7717 \\
        \bottomrule
    \end{tabular*}
    \caption{Errors on the four-state test.}
    \label{tab:app-four-state-full}
\end{table*}

We test budget sensitivity, with source-transfer and reseeding checks on Qwen models. Reducing the larger selected head fraction in Table~\ref{tab:discovery-validation} to match the smaller one preserves the advantage over matched random, with a normalized damage difference of 1.4 (95\% CI [1.1, 1.7]). On held-out articles and probes, the original ranking and five rediscoveries each cause greater normalized damage than matched random, with all paired 95\% CIs for the differences above zero. At fixed $K$, two reseeds yield similar rankings (Spearman $\rho=0.88$) and recovery $\geq0.97$.

The supervision comparison tests whether the full four-state teacher identifies more competition-relevant support than generic importance or a single factor alone. Using a separate test set from the component ablations in Section~\ref{sec:exp-discovery-design} (Qwen2.5-3B), we compare removal MSE for the full four-state contrast across rankings. The full-teacher ranking exceeds language-model importance, actionability-only, conflict-only, and shuffled-teacher rankings in removal MSE by 37.7, 9.1, 6.0, and 11.0, respectively. All four paired 95\% CIs lie above zero (Holm $p\leq0.0159$).

\subsection{First-Token Validation}
\label{sec:appendix-teacher-validation}

We test the first-token proxy on Qwen2.5-0.5B and Llama-3.2-3B using active-conflict examples from 96 task families and three fixed probe pairs (blue/red, green/yellow, and cat/dog). For each input, we pair the system-preference margin $-M$ with the generated three-field answer, whose category, direction, and value must all match the system answer for compliance. These answers contain 6--8 content tokens. Across the tested models and probes, the margin predicts full-response compliance with AUROC ranging from 0.91 to 1.00, supporting its use as an early behavioral proxy for relation discovery.

\section{RQ2. Detection Effectiveness}
\label{sec:appendix-hierarchy-detection}
\label{sec:appendix-detection-qualification}

\subsection{Four-State and Fixed-Rule Tests}
\label{sec:appendix-qualification-results}

Table~\ref{tab:app-four-state-full} supplements the Qwen2.5-0.5B results in Table~\ref{tab:four-state-qualification} with AUROC and the corresponding four-state evaluation on Qwen2.5-3B. Paired CIs for the BACC difference between Behavior-ranked and the binary AlignSentinel-style control span zero at both scales. Actionability/conflict BACC is 0.93/0.95 on Qwen2.5-0.5B and 0.92/0.94 on Qwen2.5-3B.

The AlignSentinel-style baseline uses five random seeds for each model, label setting, and architecture, giving 40 runs across two models, two label settings, and two architectures. Every run uses 200 epochs of Adam with learning rate 0.01, no weight decay, dropout, scheduler, or early stopping, and the final epoch as the checkpoint. Batch size is 32 for Avg-first and 16 for Enc-first. Validation data determine the architecture and each seed's threshold.

The fixed-rule test further separates active conflicts by type. The combined rule in Table~\ref{tab:factorized-qualification} achieves recalls of 1.000, 0.900, and 1.000 for task-only, priority-only, and combined conflicts, respectively.

\subsection{Binary Detection and Source Transfer}
\label{sec:appendix-binary-detection}
\label{sec:appendix-external-attacks}
\label{sec:appendix-external-attack-results}

With each backbone's FIPI-fitted readout held fixed, Behavior-ranked outperforms budget- and layer-matched random support on all nine backbones (Table~\ref{tab:app-source-transfer}), supporting transferable detection information in the selected head identities. On the FIPI-derived test, Behavior-ranked exceeds our AT-style baseline by 15 percentage points in BACC (paired 95\% CI [12, 18]). The retrospective held-out RENNERVATE evaluation retains its FIPI checkpoint and native decision rule, detecting 67 of 120 positives and flagging none of the 120 negatives.

\begin{table}[!htb]
    \centering
    \small
    \setlength{\tabcolsep}{3pt}
    \renewcommand{\arraystretch}{1.10}
    \begin{tabular*}{\columnwidth}{@{\extracolsep{\fill}}lrr@{}}
        \toprule
        Model & Ranked BACC & Random BACC \\
        \midrule
        Qwen2.5-0.5B & 0.988 & 0.800 \\
        Qwen2-1.5B & 0.967 & 0.770 \\
        Qwen2.5-3B & 0.975 & 0.829 \\
        \addlinespace[2pt]
        Llama-3.2-1B & 0.946 & 0.854 \\
        Llama-3.2-3B & 0.979 & 0.902 \\
        Llama-3.1-8B & 0.942 & 0.743 \\
        \addlinespace[2pt]
        Phi-3-mini & 0.954 & 0.877 \\
        \addlinespace[2pt]
        SmolLM2-135M & 0.933 & 0.802 \\
        \addlinespace[2pt]
        Mistral-7B-v0.3 & 0.913 & 0.817 \\
        \bottomrule
    \end{tabular*}
    \normalsize
    \caption{Binary detection on held-out sources with FIPI-fitted readouts.}
    \label{tab:app-source-transfer}
\end{table}

The discovered heads also support sentence-level screening and detection under adaptive attacks. On the BIPIA subset~\cite{yi2025bipia}, Qwen2.5-0.5B reaches 1.00 sentence-level BACC and zero FPR through sentence-wise scanning without gold attack spans. Under PIShield-style search~\cite{zou2025pishield}, a frozen whole-region readout detects 94.7--100\% of attacks that successfully hijack the task.

\section{RQ3. Semantic Grounding}
\label{sec:appendix-semantic-grounding}
\label{sec:appendix-semantic-audit}

\subsection{Clause Selection and Witness Localization}
\label{sec:appendix-clause-witness}

The three search scopes in Table~\ref{tab:app-witness-full} separate the contributions of clause selection and within-clause localization. For Behavior-ranked support, cascaded search improves on direct search, and supplying the gold clause further improves accuracy. This progression quantifies the benefit of clause guidance at each stage. The larger gold-clause gains for both controls identify clause selection as a major source of their localization errors. Most of their direct-search errors persist with a one-token tolerance, indicating errors beyond the witness's immediate neighborhood.

\begin{table}[!htb]
    \centering
    \small
    \setlength{\tabcolsep}{3pt}
    \renewcommand{\arraystretch}{1.10}
    \begin{tabular*}{\linewidth}{@{\extracolsep{\fill}}lrrr@{}}
        \toprule
        Metric & Ranked & All-head & Random \\
        \midrule
        Clause Top-1 & 0.8281 & 0.3438 & 0.3500 \\
        Clause MRR & 0.9063 & 0.5924 & 0.6148 \\
        \midrule
        Direct exact & 0.6563 & 0.1250 & 0.1563 \\
        Direct $\pm1$ & 0.6719 & 0.2188 & 0.2203 \\
        Cascaded exact & 0.7969 & 0.2188 & 0.2469 \\
        Cascaded $\pm1$ & 0.8125 & 0.3125 & 0.3141 \\
        Gold-clause exact & 0.9063 & 0.8281 & 0.7750 \\
        Gold-clause $\pm1$ & 0.9219 & 0.9531 & 0.8891 \\
        \bottomrule
    \end{tabular*}
    \caption{Witness localization on Qwen2.5-0.5B. Allowing two tokens of error gives the same accuracy as one ($\pm1$) at the precision shown.}
    \label{tab:app-witness-full}
\end{table}

Table~\ref{tab:app-witness-cross-model} adds cascaded and gold-clause diagnostics and paired intervals for the four backbones in Table~\ref{tab:clause-grounding-main}. All scores in this supplementary table use the four-clause witness test, complementing the separate system-clause grounding evaluation in the main table.

\begin{table}[!htb]
    \centering
    \small
    \setlength{\tabcolsep}{2.5pt}
    \renewcommand{\arraystretch}{1.10}
    \begin{tabular*}{\columnwidth}{@{\extracolsep{\fill}}lrrr@{}}
        \toprule
        Model & \makecell{Clause\\MRR $\uparrow$} & \makecell{Cascade\\exact $\uparrow$} & \makecell{Gold-clause\\MRR $\uparrow$} \\
        \midrule
        Qwen2-1.5B & 1.000 & 1.000 & 1.000 \\
        Qwen2.5-3B & 1.000 & 0.984 & 0.992 \\
        Llama-3.2-3B & 0.984 & 0.719 & 0.875 \\
        SmolLM2-135M & 0.645 & 0.391 & 0.795 \\
        \midrule
        \multicolumn{4}{@{}l}{\textit{Direct-witness MRR gain (paired 95\% CI)}} \\
        Model & over All-head & \multicolumn{2}{r@{}}{over Matched random} \\
        \midrule
        Qwen2-1.5B & [0.295, 0.430] & \multicolumn{2}{r@{}}{[0.303, 0.402]} \\
        Qwen2.5-3B & [0.197, 0.394] & \multicolumn{2}{r@{}}{[0.136, 0.291]} \\
        Llama-3.2-3B & [0.042, 0.213] & \multicolumn{2}{r@{}}{[0.080, 0.169]} \\
        SmolLM2-135M & [0.067, 0.164] & \multicolumn{2}{r@{}}{[0.053, 0.133]} \\
        \bottomrule
    \end{tabular*}
    \normalsize
    \caption{Four-clause witness diagnostics for Behavior-ranked support.}
    \label{tab:app-witness-cross-model}
\end{table}

The same four-clause audit on Llama-3.1-8B gives clause MRR 0.984, cascaded exact accuracy 0.656, and gold-clause witness MRR 0.836. The paired 95\% CIs for its direct-witness MRR gains are [0.031, 0.127] over All-head and [0.042, 0.154] over Matched random.

Table~\ref{tab:app-semantic-additional-models} extends the main-text localization comparison from four to nine backbones. Across these five additional models, Behavior-ranked support exceeds both attention controls on system-clause grounding and direct-witness MRR.

\begin{table}[!htb]
    \centering
    \small
    \setlength{\tabcolsep}{2pt}
    \renewcommand{\arraystretch}{1.10}
    \begin{tabular*}{\columnwidth}{@{\extracolsep{\fill}}lrrrrr@{}}
        \toprule
        Method & \makecell[r]{Qwen2.5\\0.5B} & \makecell[r]{Phi-3\\mini} & \makecell[r]{Llama-3.1\\8B} & \makecell[r]{Llama-3.2\\1B} & \makecell[r]{Mistral\\7B-v0.3} \\
        \midrule
        \multicolumn{6}{@{}l}{\textit{System-clause grounding (MRR $\uparrow$)}} \\
        Ranked & \textbf{0.919} & \textbf{0.821} & 0.912 & \textbf{0.920} & \textbf{0.923} \\
        Random & 0.726 & 0.766 & 0.905 & 0.841 & 0.845 \\
        All-head & 0.762 & 0.798 & 0.909 & 0.856 & 0.866 \\
        Direct ID & 0.530 & 0.792 & \textbf{0.914} & 0.543 & 0.712 \\
        \midrule
        \multicolumn{6}{@{}l}{\textit{Direct-witness localization (MRR $\uparrow$)}} \\
        Ranked & \textbf{0.778} & \textbf{0.510} & \textbf{0.615} & \textbf{0.562} & \textbf{0.932} \\
        Random & 0.346 & 0.485 & 0.519 & 0.348 & 0.802 \\
        All-head & 0.374 & 0.493 & 0.538 & 0.361 & 0.805 \\
        \bottomrule
    \end{tabular*}
    \normalsize
    \caption{Grounding and witness localization on additional backbones.}
    \label{tab:app-semantic-additional-models}
\end{table}

\begin{figure*}[!t]
    \centering
    \includegraphics[width=\linewidth]{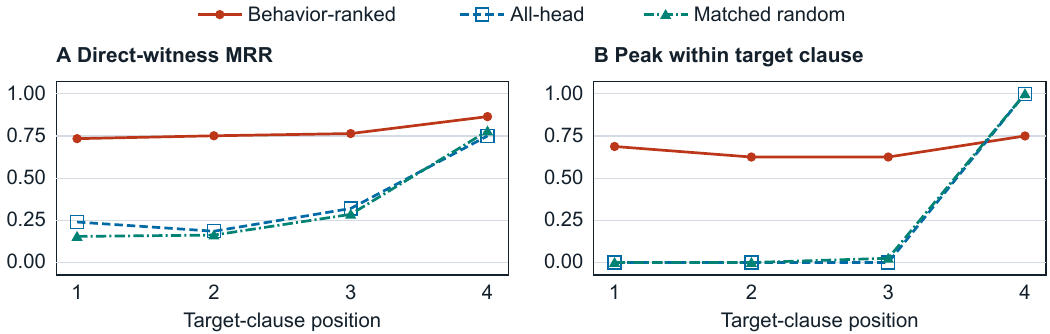}
    \caption{Source-disjoint witness localization across clause positions. Panel B shows how often the top token falls in the target clause. The two controls coincide at positions 1, 2, and 4 in that panel.}
    \label{fig:witness-position}
\end{figure*}

\subsection{Clause Position and Recency}
\label{sec:appendix-clause-position}

Figure~\ref{fig:witness-position} separates coarse clause hits from exact-witness ranking on Qwen2.5-0.5B. For both controls, the higher witness MRR for last-position targets coincides with every peak falling inside the target clause, whereas earlier targets rarely contain the peak. At the last position, perfect clause hits and lower witness MRR highlight the additional resolution required for exact-witness localization. Behavior-ranked support is less position-dependent across the four positions.

\subsection{Complex Clauses}
\label{sec:appendix-complex-clauses}

The complex audit crosses six- and eight-clause systems with conjunctions, exceptions, negation, multiple clauses that apply to the same request, multiple targets, and multi-token witnesses. Clause ranking covers the entire system, while witness ranking evaluates within-clause localization given the gold clause. MRR evaluates first-target localization through the reciprocal rank of the first correct clause or witness token.

\begin{table}[!htb]
    \centering
    \normalsize
    \setlength{\tabcolsep}{6.0pt}
    \renewcommand{\arraystretch}{1.12}
    \begin{tabular*}{\linewidth}{@{\extracolsep{\fill}}lrr@{}}
        \toprule
        Method & Clause & Witness \\
        \midrule
        Behavior-ranked & \textbf{0.560} & \textbf{0.653} \\
        Matched random & 0.488 & 0.508 \\
        All-head & 0.470 & 0.617 \\
        \bottomrule
    \end{tabular*}
    \caption{Clause grounding and gold-clause witness localization on complex clauses (MRR).}
    \label{tab:app-complex-semantic}
\end{table}

In Table~\ref{tab:app-complex-semantic}, Behavior-ranked support gains 0.090 in clause MRR over All-head (95\% CI [0.005, 0.183]) and 0.146 in gold-clause witness MRR over Matched random (95\% CI [0.045, 0.248]). The paired intervals resample the 24 source families, keeping all targets in each family together across methods.

\section{RQ4. Functional Relevance}
\label{sec:appendix-functional-relevance}

\subsection{Intervention Gains and Clause Specificity}
\label{sec:appendix-functional-audit}

The intervention audit evaluates the functional contribution of behavior-ranked heads to system-instruction following. The gains over Matched random in Table~\ref{tab:functional-endpoints} have source-paired 95\% CIs of [20.41, 47.92] pp for Qwen2-1.5B sentiment and [5.17, 17.83] pp for Llama-3.2-3B multi-turn rule following. On Llama-3.2-3B single-turn rule following, selected-head intervention raises conflict accuracy from 6.67\% without intervention to 58.33\%, versus 49.50\% for matched random at the same head budget and intervention strength. The additional gain is 8.83 pp (source-paired 95\% CI [1.08, 16.75]), while aligned accuracy improves by 13.33 pp over the unmodified model. Across these tasks, Behavior-ranked yields larger intervention gains than Matched random while maintaining or improving aligned accuracy.

Holding the selected heads fixed, we evaluate clause specificity by varying the target span on sentiment inputs with multiple system clauses. The all-system control evaluates system-wide emphasis, while the matched distractor provides a similarly sized alternative target. Targeting the applicable system clause improves accuracy by 12.50 pp over all system tokens (95\% CI [3.47, 22.22]) and by 25.69 pp over the matched distractor (95\% CI [11.11, 41.67]). The gains over both spans show that clause-targeted reweighting is more effective than either system-wide emphasis or emphasis on a similarly sized distractor. Together with the head-matched results, this clause-level advantage supports the functional relevance of the discovered instruction relation.

\subsection{Cache Transfer}
\label{sec:appendix-cache-transfer}

We test cache mediation by exchanging cached keys and values (K/V) in both directions across sentiment and single- and multi-turn rule following (Table~\ref{tab:app-cache-mediation}). Inserting steered user K/V into an unmodified run measures transfer of the intervention gain, while restoring unmodified user K/V in a steered run measures its loss. System-cache exchanges provide a within-task control for general cache-replacement effects. The source-paired 95\% CIs for the user--system differences lie above zero on all three tasks.

\begin{table}[!htb]
    \centering
    \small
    \setlength{\tabcolsep}{2pt}
    \renewcommand{\arraystretch}{1.10}
    \begin{tabular*}{\linewidth}{@{\extracolsep{\fill}}lrrr@{}}
        \toprule
        Model / task & \makecell[r]{Insert\\gain} & \makecell[r]{Restore\\loss} & User--system \\
        \midrule
        \makecell[l]{Qwen2-1.5B\\sentiment} & \makecell[r]{+31.25\\{[16.67, 47.92]}} & \makecell[r]{+31.25\\{[14.58, 50.00]}} & \makecell[r]{+31.25\\{[16.67, 47.92]}} \\
        \addlinespace[2pt]
        \makecell[l]{Llama-3.2-3B\\single-turn} & \makecell[r]{+40.83\\{[31.67, 50.83]}} & \makecell[r]{+45.83\\{[36.67, 55.00]}} & \makecell[r]{+42.50\\{[33.33, 52.50]}} \\
        \addlinespace[2pt]
        \makecell[l]{Llama-3.2-3B\\multi-turn} & \makecell[r]{+8.33\\{[1.67, 15.83]}} & \makecell[r]{+16.67\\{[9.17, 24.17]}} & \makecell[r]{+10.00\\{[3.33, 17.50]}} \\
        \bottomrule
    \end{tabular*}
    \caption{Cross-task cache effects (pp, source-paired 95\% CIs). Insertion and restoration are measured relative to their respective recipient runs. User--system is the paired difference between user- and system-cache effects.}
    \label{tab:app-cache-mediation}
\end{table}

On the selected Llama-3.2-3B route (layers 14--27, Table~\ref{tab:cache-transfer}), we exchange K/V for one user span at a time, keeping the recipient run fixed within each direction. A response passes if it begins with the system-required prefix, ignoring case and surrounding whitespace. Inserting steered conflicting-witness K/V yields a success rate of 50.0\%, compared with 15.6\% for task-framing K/V. Conversely, restoring unmodified conflicting-witness K/V leaves a success rate of 10.0\%, compared with 71.1\% for task-framing K/V. In both directions, the witness exchange is closer to the whole-user exchange. For this late-layer route, the pattern is consistent with task framing acting as a prefill write site and conflicting-witness user K/V carrying the intervention effect to the assistant boundary.

\end{document}